\documentclass[10pt,twocolumn,letterpaper]{article}
\usepackage[pagenumbers]{cvpr}

\newcommand{\mv}{m^{\mathrm{v}}}          
\newcommand{\mrf}{m^{\mathrm{RF}}}        
\newcommand{\mrfbar}{\bar{m}^{\mathrm{RF}}} 

\usepackage{microtype}

\usepackage{booktabs}
\usepackage{colortbl}
\definecolor{rank1}{HTML}{F5C9C6}
\definecolor{rank2}{HTML}{F9DEBA}
\definecolor{rank3}{HTML}{E1EBC9}
\colorlet{rankone}{rank1}\colorlet{ranktwo}{rank2}\colorlet{rankthree}{rank3}   
\newcommand{\rankone}[1]{{\setlength{\fboxsep}{1pt}\colorbox{rank1}{#1}}}
\newcommand{\ranktwo}[1]{{\setlength{\fboxsep}{1pt}\colorbox{rank2}{#1}}}
\newcommand{\rankthree}[1]{{\setlength{\fboxsep}{1pt}\colorbox{rank3}{#1}}}
\usepackage{multirow}
\usepackage{cuted}
\usepackage{caption}
\newcommand{\ranknote}{The best, second-best, and third-best results are highlighted in \colorbox{rankone}{1st}, \colorbox{ranktwo}{2nd}, and \colorbox{rankthree}{3rd}, respectively.}
\usepackage{placeins}

\usepackage{stfloats}
\definecolor{cvprblue}{rgb}{0.21,0.49,0.74}
\usepackage[breaklinks,colorlinks,allcolors=cvprblue]{hyperref}

\title{WiGS: WiFi-Informed Gaussian Splatting for Physically Grounded Reconstruction and Relighting}

\author{%
  Weiying Chen$^{1}$ \qquad Hongliang Li$^{2}$ \qquad Hang Li$^{2}$ \qquad Zhitang Chen$^{3}$\\[4pt]
  {\normalsize $^{1}$University of Alberta \qquad $^{2}$Huawei Noah's Ark Lab, Canada}\\
  {\normalsize $^{3}$Huawei Noah's Ark Lab, Hong Kong SAR, China}%
}

\begin{document}
\maketitle

\begin{strip}
    \centering
    \includegraphics[width=0.96\textwidth]{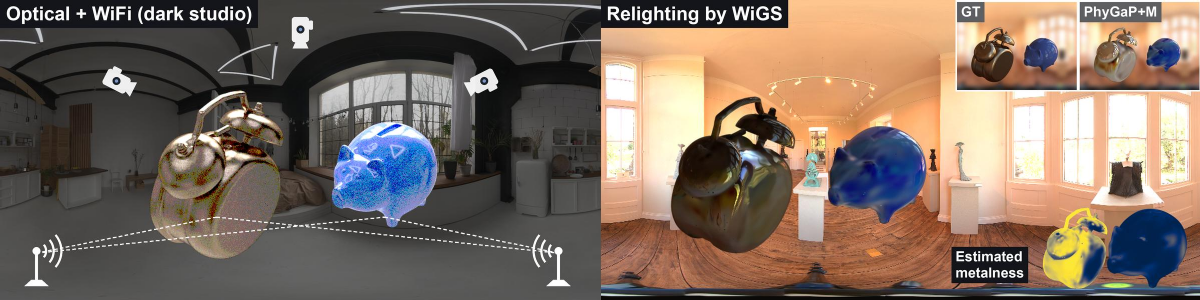}
    \captionsetup{hypcap=false}
    \captionof{figure}{\textbf{WiGS recovers the material from dim views and Wi-Fi, and enables plausible relighting.} Left: an aluminum alarm clock and a ceramic piggy bank, observed by a camera at the dark light level of a studio environment map and by Wi-Fi links. Right: relighting of the objects reconstructed by WiGS under a new indoor environment map. Top right: the ground truth and the optical-only baseline PhyGaP+M  under the same relighting. Bottom right: the metalness estimated by WiGS, metal for the clock and non-metal for the piggy bank.}
    \captionsetup{hypcap=true}
    \label{fig:teaser}
\end{strip}

\begin{abstract}
Physically based inverse rendering with Gaussian splatting
estimates geometry, materials, and illumination to enable relighting. However, conductors and dielectrics can exhibit similar appearances
under limited illumination, leading to ambiguous material estimates
and inaccurate relighting.
We present \textbf{WiGS}, a joint optical--RF inverse rendering
framework that leverages Wi-Fi observations to reduce this ambiguity.
RF responses depend on electromagnetic
material properties, including permittivity and conductivity,
independently of visible illumination.
WiGS couples a conductor-aware Gaussian surfel renderer with a
differentiable Wi-Fi forward model that predicts material-dependent
scattering from reconstructed geometry.
Learned RF conductor scores are aligned with optical metalness,
providing complementary material constraints without requiring
polarimetric observations.
When polarization is available, RF-conditioned gating selectively
applies Stokes supervision according to the inferred material
properties, reducing conflicting constraints on conductive surfaces
but preserving useful dielectric cues.
Experiments on three datasets 
demonstrate improved material discrimination and more balanced
relighting under novel illumination.
\end{abstract}

\section{Introduction}
\label{sec:intro}

Physically based inverse rendering with 3D Gaussian Splatting
(3DGS)~\cite{kerbl3dgs} aims to recover geometry, material
reflectance, and illumination for novel-view synthesis and relighting.
However, high-fidelity novel-view synthesis under the original
illumination does not guarantee physically correct material estimates.
Conductors and dielectrics can reproduce similar RGB appearances
through different reflectance decompositions, yet behave differently
under novel illumination.
This \emph{material ambiguity} can remain hidden during
novel-view synthesis and emerge as incorrect colors, reflections,
and shading during relighting.

Recent Gaussian inverse rendering methods improve material
decomposition through physically based shading and light
transport~\cite{gigs,irgs,irgspp2026}.
Polarimetric approaches~\cite{neisfpp2025,phygap2026}
provide additional material-sensitive cues through polarized
reflection.
Nevertheless, more expressive reflectance models do not
necessarily resolve material ambiguity from optical observations,
particularly under low illumination.
Moreover, polarimetric supervision depends on accurate
material-dependent reflection models and may introduce conflicting
constraints when material identity or reflection behavior
is uncertain.

Wi-Fi sensing offers complementary material evidence through
electromagnetic interactions governed by properties such as
permittivity and conductivity, independently of visible illumination.
Recent work explores RF-based scene understanding through
radio-field prediction~\cite{point2radio2026} and material-property
estimation~\cite{viwi2026}.
Although RF observations have limited spatial resolution and
entangle material responses with propagation geometry and
antenna configuration, reliable material-sensitive RF measurements
can complement image-based reconstruction by providing
independent evidence for material estimation.

To address this ambiguity, we propose
\emph{WiGS: WiFi-Informed Gaussian Splatting for Physically
Grounded Reconstruction and Relighting}, a joint optical--RF
inverse rendering framework combining multi-view RGB images,
Wi-Fi measurements, and optional polarization observations.
By integrating RF-derived material evidence with conductor-aware
Gaussian rendering and adaptive polarimetric supervision,
WiGS reduces material ambiguity while supporting novel-view
synthesis and physically grounded relighting. Our contributions are as follows.
\begin{enumerate}
  \item \textbf{Conductor-aware Gaussian inverse rendering.}
  We integrate dielectric and conductor Fresnel models into
  RGB and optional Stokes rendering through a unified
  continuous-metalness representation.

  \item \textbf{WiFi-informed material disambiguation.}
  We introduce a differentiable RF forward model that estimates
  object-level conductor scores from calibrated, object-associated
  Wi-Fi measurements, providing complementary
  material-discriminative evidence to improve optical material
  estimation and relighting.

  \item \textbf{RF-conditioned polarimetric supervision.}
  We introduce a two-level gating mechanism based on RF-derived
  object-level conductor scores and rendered pixel-level metalness.
  The resulting gates selectively suppress Stokes supervision
  on conductive materials while preserving RGB supervision.
\end{enumerate}

\section{Related Work}
\label{sec:related}
\begin{figure*}[t]
  \centering
  \includegraphics[width=\textwidth]{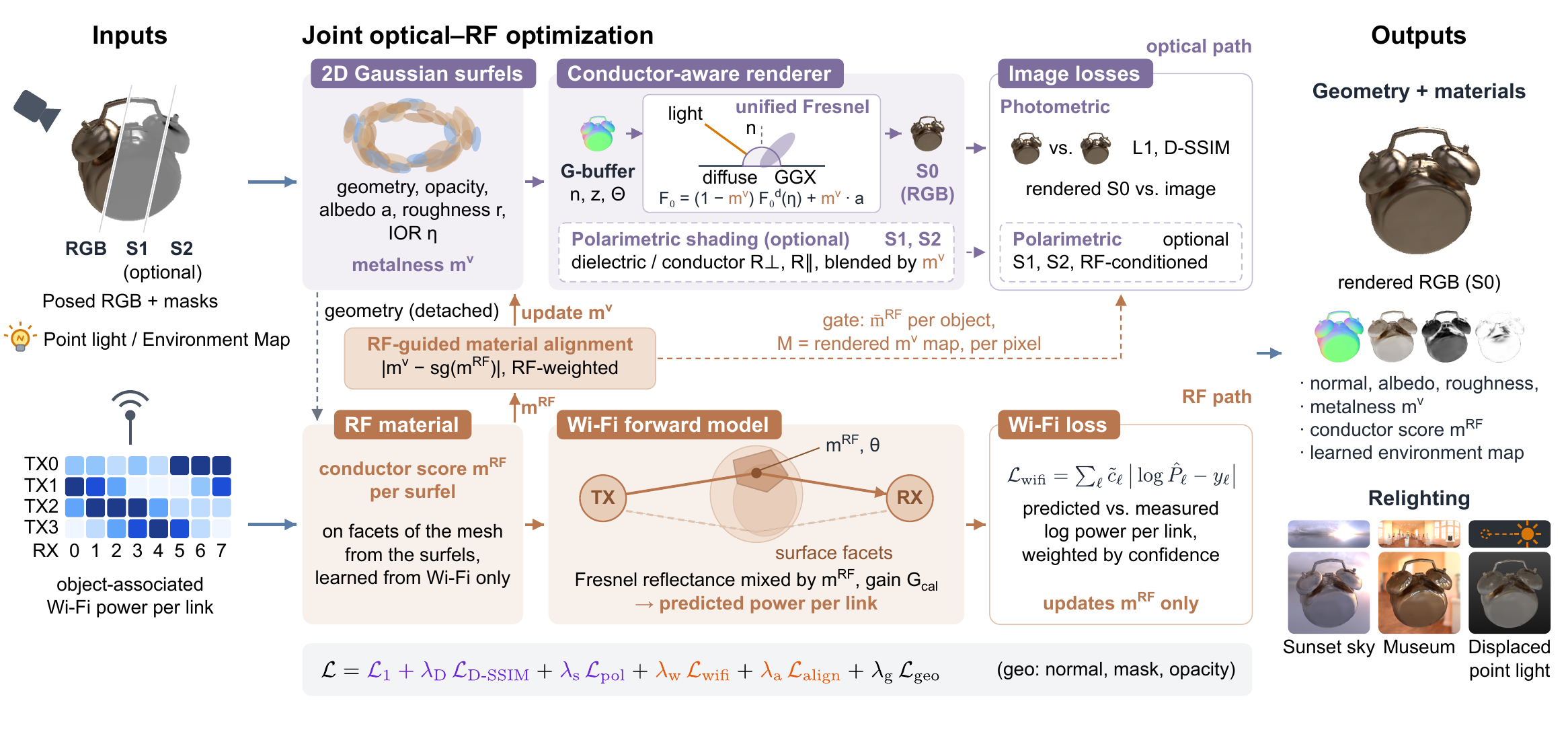}
  \caption{\textbf{Overview of WiGS.} We optimize 2D Gaussian surfels that carry geometry, the material parameters $\Theta=(\mathbf{a},r,\eta,\mv)$ (albedo, roughness, dielectric index, metalness), and an RF conductor score $\mrf$. The conductor-aware renderer composites normals $\mathbf{n}$, depth $z$, and $\Theta$ into a G-buffer and shades it with the unified Fresnel term $F_0=(1-\mv)F_0^{\mathrm{d}}(\eta)+\mv\,\mathbf{a}$ (\cref{sec:method_renderer}). The Wi-Fi forward model evaluates first-order facet reflection on the mesh extracted from the surfels, at the incidence angle $\theta$ of each facet and with a gain $G_{\mathrm{cal}}$ calibrated on the empty room, and predicts $\hat P_\ell$ (\cref{sec:method_wifi}). The alignment term pulls $\mv$ toward $\mrf$ through a stop-gradient $\mathrm{sg}$, weighted by how strongly the links observe each surfel. The object-level RF-weighted mean $\mrfbar$ and the pixel-level rendered metalness map $M$ gate where polarimetric supervision is applied (\cref{sec:method_fusion}).}
  \label{fig:overview}
\end{figure*}

\subsection{Gaussian-Based Inverse Rendering and Relighting}
\label{sec:related_gaussian}

Gaussian-based inverse rendering extends Gaussian splatting~\cite{kerbl3dgs}
with BRDF-based shading and illumination estimation for relighting~\cite{gsir2024,gaussianshader2024,r3dg2024}.
GI-GS~\cite{gigs} and IRGS~\cite{irgs} model indirect illumination
and inter-reflections, while IRGS++~\cite{irgspp2026}
extends light transport to glossy and metallic surfaces.
AEGIR~\cite{aegir2026} further considers local area emitters
beyond distant environment lighting.

For reflective reconstruction, surface-oriented Gaussians
improve normal estimation~\cite{huang2dgs,dai2024surfels},
while deferred shading evaluates reflectance using
pixel-level material attributes~\cite{dr3dgs2024,refgaussian2025,refgs2025,rgsdr2025}.
Other approaches improve geometry~\cite{gs2dgs,glossygs,gsror2},
near-field illumination modeling~\cite{envgs2025},
or material consistency across views~\cite{materialrefgs}.
However, material recovery from optical observations alone
remains ambiguous when reflectance and illumination are coupled,
particularly for metals and poorly illuminated scenes.
WiGS introduces independent RF-derived material constraints
into Gaussian inverse rendering to improve material estimation
and guide polarimetric supervision for relighting.

\subsection{Material-Aware and Polarimetric Rendering}
\label{sec:related_material}

Physically based inverse rendering uses microfacet BRDFs~\cite{walter2007}
and image-based lighting~\cite{karis2013} to recover material reflectance.
Metallic-roughness models~\cite{burley2012} blend dielectric and
conductor responses, while complex refractive indices describe
conductor Fresnel reflectance~\cite{gulbrandsen2014}.
Polarimetric BRDFs~\cite{baek2018} and polarized path tracing~\cite{mitsuba3}
further model material-dependent polarization using Stokes parameters. Polarization has been explored for neural inverse rendering and
geometry recovery~\cite{pandora,pisr2024,nersp2024}.
NeISF~\cite{neisf2024} models polarized incident illumination,
while NeISF++~\cite{neisfpp2025} supports both conductors and
dielectrics with known material classes.
Gaussian-based methods~\cite{polgs,phygap2026,polarguide2025}
leverage polarization for geometry estimation, reflection separation,
and relighting.
However, modeling both material types does not resolve their ambiguity
from optical observations alone.
WiGS combines conductor-aware RGB and Stokes rendering with RF-derived
material evidence to constrain metalness and gate polarimetric supervision.

\subsection{RF-Guided 3D Reconstruction}
\label{sec:related_rf}

RF sensing provides material-dependent evidence through electromagnetic
propagation, independent of visible illumination~\cite{rfmatsurvey2024,wieps2020}.
Differentiable radio ray tracing enables material calibration
from channel measurements~\cite{sionnart2023,hoydis2024learning}.
Neural and Gaussian radio fields model wireless propagation~\cite{nerf2,gsrf2025,rf3dgs2026},
and Point2Radio predicts radio fields from material-aware point clouds~\cite{point2radio2026}.
GeRaF reconstructs geometry from RF measurements~\cite{geraf2025}.
URF-GS combines visual and RF observations to construct 3D radio maps~\cite{urfgs2026},
while ViWi uses vision and WiFi to estimate volumetric mechanical properties~\cite{viwi2026}.
In contrast, WiGS uses RF-derived material evidence to constrain
Gaussian inverse rendering and adaptively gate polarimetric supervision
for relighting.

\section{Method}
\label{sec:method}

Figure~\ref{fig:overview} illustrates the overall framework of WiGS. Given a set of posed images $\{I_k\}$ with foreground masks, optional linear Stokes images $\{(S_{1,k},S_{2,k})\}$ captured by a polarization camera, and object-associated
RF power observations $\{P_\ell\}$ over transmitter--receiver links $\ell$, WiGS reconstructs the object as 2D Gaussian surfels with geometry, material parameters $\Theta=\{\mathbf{a},r,\eta,\mv\}$, and RF conductor scores $\mrf$, together with scene illumination. The reconstructed representation supports novel-view rendering and relighting under new illumination conditions.

Our framework consists of three components. First, a conductor-aware Gaussian renderer (\cref{sec:method_renderer}) unifies dielectric and conductor reflectance through a continuous metalness parameter in both RGB and Stokes rendering. Second, a differentiable Wi-Fi forward model (\cref{sec:method_wifi}) leverages RF measurements and reconstructed geometry to improve material property estimation beyond RGB-only reconstruction. Third, an RF-conditioned gating mechanism (\cref{sec:method_fusion}) uses the inferred RF conductor scores and rendered metalness to selectively apply Stokes supervision to dielectric regions. The complete training objective is presented in \cref{sec:method_loss}.

\subsection{Conductor-Aware Gaussian Rendering}
\label{sec:method_renderer}

\begin{figure}[t]
  \centering
  \includegraphics[width=\columnwidth]{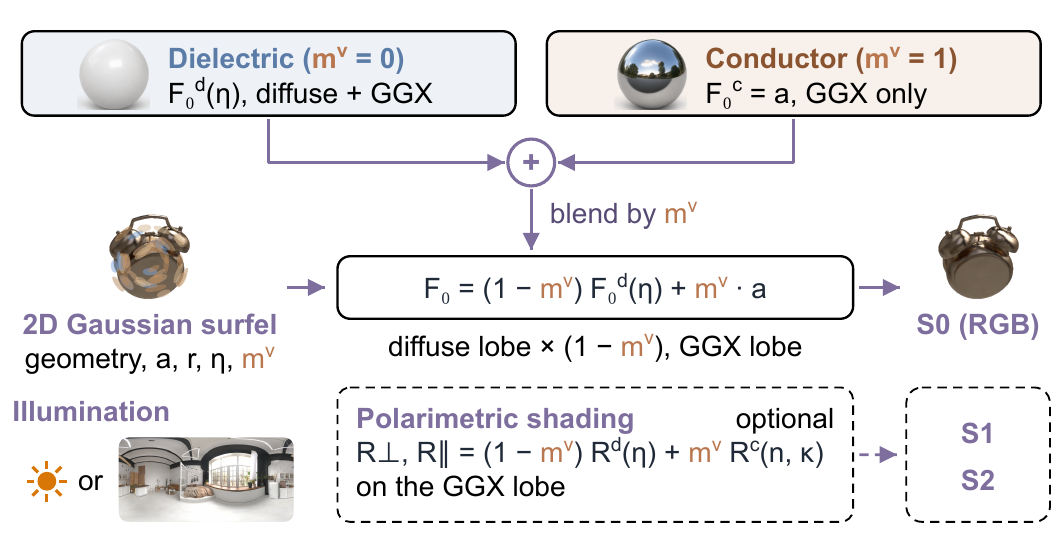}
\caption{
\textbf{Conductor-aware renderer.}
Each 2D Gaussian surfel carries geometry and material parameters
$(\mathbf{a},r,\eta,\mv)$.
Metalness $\mv$ blends dielectric and conductor Fresnel responses
for RGB rendering ($F_0 \rightarrow \hat S_0$)
and optional polarimetric rendering
($R_\perp,R_\parallel \rightarrow \hat S_1,\hat S_2$).
The associated RF conductor score $\mrf$ supports RF modeling
and cross-modal gating.
}
  \label{fig:renderer}
\end{figure}

\paragraph{Unified Conductor–dielectric Representation.}
We represent the object as 2D Gaussian surfels~\cite{huang2dgs}, each parameterized by a center, two tangent axes, scales, opacity, and material attributes. Following deferred Gaussian shading~\cite{refgaussian2025}, we rasterize normals, depth, and material attributes into per-pixel G-buffers for subsequent RGB and Stokes rendering~\cite{phygap2026}. Our unified material representation comprises albedo $\mathbf{a}\in[0,1]^3$, roughness $r\in[0,1]$, dielectric index of refraction $\eta\in[\eta_{\min},\eta_{\max}]$, and metalness $\mv\in[0,1]$, together with an edge-tint parameter
$\mathbf{g}$ for conductor Stokes rendering.

\paragraph{Unified Fresnel term.}
Different from workflows with fixed dielectric reflectance~\cite{irgspp2026}
or predefined material masks~\cite{neisfpp2025}, we jointly estimate material type and reflectance parameters. Specifically, we model dielectric and conductor reflectance through a continuous
metalness parameter $\mv$, as shown in~\cref{fig:renderer}.
For dielectrics, the normal-incidence Fresnel reflectance is
determined by the index of refraction $\eta$:
\begin{equation}
  F_0^{\mathrm{d}}(\eta)
  = \left(\frac{\eta-1}{\eta+1}\right)^2 .
  \label{eq:f0_diel}
\end{equation}

For conductors, we adopt the artist-friendly parameterization
of Gulbrandsen~\cite{gulbrandsen2014}, where the albedo
$\mathbf{a}$ specifies the normal-incidence reflectance
$F_0^{\mathrm{c}}=\mathbf{a}$ used in RGB shading, while the
edge tint $\mathbf{g}$ determines the angular Fresnel
response in Stokes rendering through a complex refractive
index $n+j\kappa$.

Metalness blends the two normal-incidence reflectances:
\begin{equation}
  F_0 = (1-\mv)\,F_0^{\mathrm{d}}(\eta) + \mv\,\mathbf{a},
  \label{eq:f0_blend}
\end{equation}
while the diffuse contribution is weighted by $(1-\mv)$.

\paragraph{RGB shading.}
We use deferred diffuse--specular shading with a GGX microfacet BRDF~\cite{refgaussian2025}.
The diffuse component is weighted by $(1-\mv)$, while the specular
component uses the blended Fresnel reflectance $F_0$ from
\cref{eq:f0_blend}.
Illumination combines known or learned direct lighting with a
learned environment map, with additional indirect reflections
for environment-lit scenes.
The rendered RGB image corresponds to the Stokes intensity $S_0$.
Further rendering details are provided in the Supplementary Material.
\paragraph{Polarimetric shading.}
Following the dielectric polarimetric reflection models of
PANDORA and PhyGaP~\cite{pandora,phygap2026},
we compute the linear Stokes components from diffuse and
specular reflection.
We extend the specular Fresnel model to conductors using
the complex refractive index $(n,\kappa)$ from~\cite{gulbrandsen2014}, while retaining the dielectric
Fresnel coefficients determined by $\eta$.
Two branches are blended by metalness:
\begin{equation}
  R_{\perp,\parallel}
  = (1-\mv)\,R^{\mathrm{d}}_{\perp,\parallel}(\eta)
  + \mv\,R^{\mathrm{c}}_{\perp,\parallel}(n,\kappa).
  \label{eq:stokes_blend}
\end{equation}
The specular contribution is
$L_{\mathrm{s}}[1,\rho_{\mathrm{s}}\cos 2\psi,
-\rho_{\mathrm{s}}\sin 2\psi]^{\top}$,
where
$\rho_{\mathrm{s}}=(R_\perp-R_\parallel)/
(R_\perp+R_\parallel)$
and $\psi$ is the incidence-plane angle relative to the
measurement's Stokes reference axis.
The diffuse contribution is
$L_{\mathrm{d}}[1,\rho_{\mathrm{d}}\cos 2\phi,
-\rho_{\mathrm{d}}\sin 2\phi]^{\top}$,
where $\rho_{\mathrm{d}}$ is determined by dielectric Fresnel
transmittance and $\phi$ is the normal azimuth.
The diffuse contribution vanishes for conductors through
the $(1-\mv)$ factor.
\paragraph{Optimization.}
We optimize RGB reconstruction with an $\ell_1$ and D-SSIM loss,
together with normal-consistency, normal-smoothness,
$\ell_2$ mask, and opacity regularization.
When polarization measurements are available,
we additionally apply an $\ell_1$ loss on the rendered
$S_1$ and $S_2$, weighted by the RF-conditioned gate
(\cref{sec:method_fusion}). 
Material optimization proceeds in two stages.
Initially, the conductor edge tint is tied to each surfel's
albedo while metalness $\mv$ is optimized.
After $T_m$ iterations, metalness is frozen, and a global
edge tint $\mathbf{g}$ is initialized from the opacity-weighted
albedo of metallic surfels and kept fixed.

\subsection{WiFi-Informed Material Constraints}
\label{sec:method_wifi}

RF responses depend on material properties as well as propagation geometry and antenna configuration, and their observable forms vary across sensing setups. We use per-link RF observations as material-discriminative evidence to constrain optical inverse rendering. Object-associated scattering power from simulated Tx--Rx links are employed to construct a differentiable RF forward model that relates these observations to a learnable per-surfel conductor score.

\paragraph{Differentiable Wi-Fi forward model.}
We use a first-order facet model to predict the object-scattered
power of each transmitter--receiver link $\ell$ from the
reconstructed geometry and material properties.
A mesh extracted from the Gaussian surfels is divided into
triangular facets, each associated with its nearest surfel.
For facet $k$, the geometric weight $w_k(\ell)$ accounts for
its area, orientation, antenna gains, propagation distances,
and visibility.

Each surfel has an RF conductor score $\mrf_i\in[0,1]$
that blends dielectric and conductor responses.
We denote the Fresnel power reflectance by
$\Gamma(\theta,\tilde\varepsilon)$, computed as the
polarization-weighted sum of the squared magnitudes of
the s- and p-polarized Fresnel reflection coefficients. $\theta$ is the incidence angle and
$\tilde\varepsilon$ is the complex relative permittivity.

We select a shared pair of RF material parameters
$(\hat\varepsilon,\hat\sigma_c)$ through a physically
bounded discrete search.
The dielectric branch uses $\hat\varepsilon$, while the
conductor branch uses
$\hat{\tilde\varepsilon}
=\hat\varepsilon-j\hat\sigma_c/(\omega\varepsilon_0)$. The predicted scattered power is
\begin{equation}
  \hat P_\ell = G_{\mathrm{cal}}\sum_k w_k(\ell)
  \Big[
    \mrf_{i(k)}\,\Gamma(\theta_k,\hat{\tilde\varepsilon})
    + (1-\mrf_{i(k)})\,\Gamma(\theta_k,\hat\varepsilon)
  \Big],
  \label{eq:wifi_forward}
\end{equation}

where $i(k)$ denotes the surfel associated with facet $k$,
$\theta_k$ is the incidence angle, and $\Gamma$ is the
Fresnel power reflectance.
The gain $G_{\mathrm{cal}}$ is calibrated once per scene using
empty-room measurements to preserve absolute power information.
The selected material parameters $(\hat\varepsilon,\hat\sigma_c)$ are periodically updated
as the reconstruction evolves, with a minimum conductor
conductivity to maintain separation between the two branches.
For each link, measurements across channels and repetitions
are summarized by the mean log power $y_\ell$ and a per-link
confidence $c_\ell$ derived from their spread.

\paragraph{Wi-Fi loss.}
The Wi-Fi term is a confidence-weighted $\ell_1$ loss in
log power over the usable links $\mathcal{U}$
(finite target, non-negligible power, and non-zero weight):
\begin{equation}
  \mathcal{L}_{\mathrm{wifi}}
  = \sum_{\ell\in\mathcal{U}}
  \tilde c_\ell\,\big|\log \hat P_\ell-y_\ell\big|,
  \label{eq:wifi_loss}
\end{equation}
where $\tilde c_\ell$ denotes the confidence normalized over
$\mathcal{U}$.
Gradients flow only to the RF conductor scores $\mrf_i$,
while the geometry, visibility, and facet weights
$w_k(\ell)$ in \cref{eq:wifi_forward} remain fixed during
each optimization interval and are periodically updated
from the reconstructed mesh.
Thus, the Wi-Fi loss updates material estimates without
directly optimizing geometry. We examine the limited material information carried by
Wi-Fi polarization in the Supplementary Material.
\paragraph{Coupling to the optical material.}
We maintain a separate RF conductor score $\mrf_i$ for each surfel,
optimized by \cref{eq:wifi_loss}, and align it with the optical
metalness $\mv_i$ through a confidence-weighted loss:
\begin{equation}
  \begin{aligned}
  \mathcal{L}_{\mathrm{align}} &=
  \frac{\sum_i q_i\,\big|\mv_i-\mathrm{sg}(\mrf_i)\big|}
       {\sum_i q_i},\\
  q_i &=
  \frac{\sum_{\ell} c_\ell\,w_i(\ell)}
       {\max_{i'}\sum_{\ell} c_\ell\,w_{i'}(\ell)},
  \end{aligned}
  \label{eq:align}
\end{equation}
where $\mathrm{sg}$ denotes stop-gradient and $w_i(\ell)$
aggregates the facet weights associated with surfel $i$.
The confidence $q_i$ reflects the RF coverage of each surfel,
so the alignment loss guides optical metalness primarily where
RF evidence is available.
Keeping the two representations separate also provides an
RF-only material estimate for the cross-modal gating
in \cref{sec:method_fusion}.

\begin{figure*}[t]
  \centering
  \includegraphics[width=0.96\textwidth]{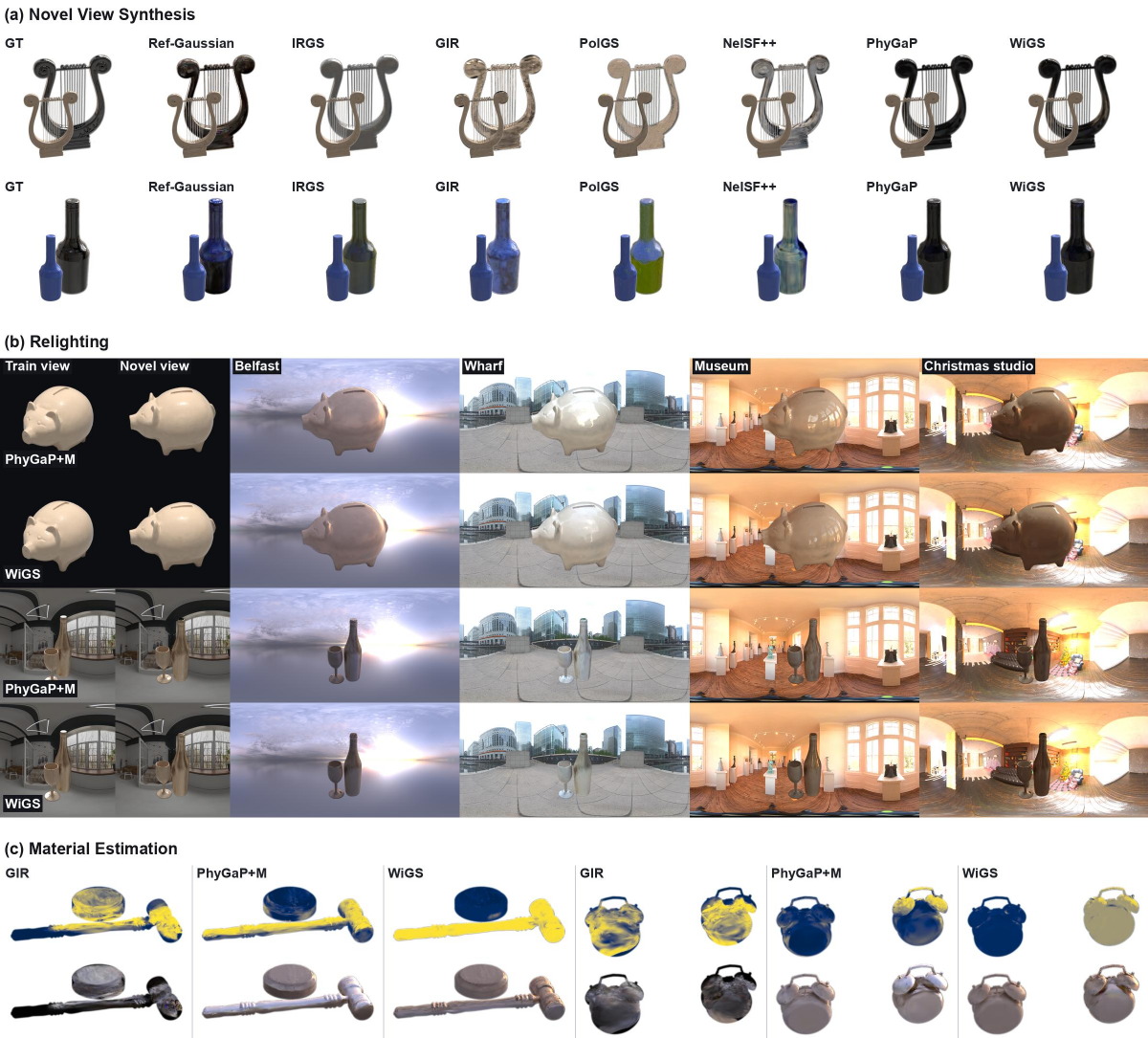}
  \caption{(a) Novel view synthesis. Held-out RGB views and specular components (GT without diffuse reflection); (b) relighting of the held-out view against existing methods. Top two rows: trained under normal-intensity point lighting;
bottom two rows: trained under normal-intensity studio environment lighting; (c) material estimation, yellow marks metal and dark blue marks non-metal in the estimated metalness maps; the row below shows the relighting of the same three methods under Belfast. Ref-Gaussian appears in (a) only: its diffuse appearance is tied to the training light and does not support relighting.}
  \label{fig:qual}
\end{figure*}

\begin{table*}[t]
  \centering
  \small
  \setlength{\tabcolsep}{4pt}
  \resizebox{\textwidth}{!}{%
  \begin{tabular}{l ccc cccc cccc cc cc}
    \toprule
    & \multicolumn{3}{c}{Inputs} & \multicolumn{4}{c}{Material-Twin (Normal light level)} & \multicolumn{4}{c}{Material-Twin (Dark light level)} & \multicolumn{2}{c}{SMVP3D~\cite{nersp2024}} & \multicolumn{2}{c}{RMVP3D~\cite{nersp2024}} \\
    \cmidrule(lr){2-4}\cmidrule(lr){5-8}\cmidrule(lr){9-12}\cmidrule(lr){13-14}\cmidrule(lr){15-16}
    Method & RGB & Pol. & RF & PSNR$\uparrow$ & CosD$\downarrow$ & $\mv$-MAE$\downarrow$ & Acc.$\uparrow$ & PSNR$\uparrow$ & CosD$\downarrow$ & $\mv$-MAE$\downarrow$ & Acc.$\uparrow$ & PSNR$\uparrow$ & CosD$\downarrow$ & PSNR$\uparrow$ & CosD$\downarrow$ \\
    \midrule
    \multicolumn{16}{l}{\textit{Trained under the studio environment map}} \\
    Ref-Gaussian~\cite{refgaussian2025}    & \checkmark &  &  & \rankone{28.23} / 29.19 & 88.0 / 42.3 & -- & -- & \rankone{23.98} / \rankthree{24.88} & 81.1 / \ranktwo{48.6} & -- & -- & \rankone{25.18} & 28.8 & \ranktwo{27.78} & 87.9 \\
    IRGS~\cite{irgs}                       & \checkmark &  &  & 21.70 / 27.90 & \rankone{50.1} / \rankone{32.9} & -- & -- & 20.23 / \rankone{26.10} & \ranktwo{60.5} / \rankone{40.5} & -- & -- & 23.63 & \rankthree{26.9} & 25.12 & \rankthree{68.8} \\
    GIR~\cite{gir}                         & \checkmark &  &  & 20.21 / 18.49 & 229.0 / 210.2 & \rankthree{0.321} / 0.522 & \ranktwo{0.86} / \ranktwo{0.29} & 18.24 / 18.21 & 222.7 / 211.0 & \rankthree{0.296} / 0.514 & \ranktwo{0.89} / \ranktwo{0.46} & 22.87 & 65.0 & 21.35 & 180.5 \\
    PolGS~\cite{polgs}                     & \checkmark & \checkmark &  & 22.89 / 23.79 & 64.3 / 68.1 & -- & -- & 18.67 / 18.17 & \rankone{57.6} / \rankthree{66.6} & -- & -- & 22.84 & 41.5 & 24.59 & \ranktwo{60.2} \\
    PhyGaP~\cite{phygap2026}               & \checkmark & \checkmark &  & 22.14 / \rankone{30.27} & 68.3 / \rankthree{35.6} & -- & -- & 19.27 / 23.38 & 82.5 / 67.5 & -- & -- & 24.98 & 27.2 & 25.66 & 123.6 \\
    NeISF++~\cite{neisfpp2025}$^\dagger$   & \checkmark & \checkmark &  & 24.91 / 26.06 & 69.8 / 49.5 & -- & -- &  &  & -- & -- & 12.49 & 369.2 & -- & -- \\
    \midrule
    PhyGaP+M                               & \checkmark & \checkmark &  & 25.35 / \rankthree{29.94} & \ranktwo{52.4} / 36.7 & 0.342 / \rankthree{0.137} & \rankone{1.00} / \rankone{1.00} & \rankthree{20.43} / 23.37 & \rankthree{71.9} / 67.6 & 0.415 / \ranktwo{0.131} & \rankthree{0.86} / \rankone{1.00} & \ranktwo{25.08} & \rankone{26.1} & 26.31 & 121.9 \\
    WiGS ($\mathcal{L}_{\mathrm{wifi}}$)   & \checkmark &  & \checkmark & \ranktwo{26.13} / 29.11 & \rankthree{57.5} / 55.4 & \ranktwo{0.128} / \ranktwo{0.119} & \rankone{1.00} / \rankone{1.00} & \ranktwo{22.24} / \ranktwo{25.01} & 75.8 / 76.2 & \ranktwo{0.162} / \rankthree{0.172} & \rankone{1.00} / \rankone{1.00} & 24.14 & 46.6 & \rankone{28.49} & \rankone{52.6} \\
    WiGS (full)                            & \checkmark & \checkmark & \checkmark & \rankthree{25.69} / \ranktwo{30.00} & 60.7 / \ranktwo{34.3} & \rankone{0.119} / \rankone{0.060} & \rankone{1.00} / \rankone{1.00} & 20.42 / 23.48 & 76.7 / 71.1 & \rankone{0.148} / \rankone{0.098} & \rankone{1.00} / \rankone{1.00} & \rankthree{25.07} & \ranktwo{26.3} & \rankthree{26.41} & 104.5 \\
    \midrule
    \multicolumn{16}{l}{\textit{Trained under the room point light}} \\
    Ref-Gaussian~\cite{refgaussian2025}    & \checkmark &  &  & \ranktwo{26.48} / \rankthree{28.74} & 63.9 / 39.2 & -- & -- & \rankone{24.89} / \ranktwo{25.97} & \rankthree{67.6} / \ranktwo{46.3} & -- & -- & -- & -- & -- & -- \\
    IRGS~\cite{irgs}                       & \checkmark &  &  & 22.91 / 26.23 & \rankone{44.1} / 37.2 & -- & -- & \rankthree{21.92} / \rankthree{25.90} & \rankone{54.1} / \rankone{41.0} & -- & -- & -- & -- & -- & -- \\
    GIR~\cite{gir}                         & \checkmark &  &  & 19.10 / 17.71 & 222.1 / 207.5 & 0.446 / 0.532 & \rankthree{0.75} / \rankthree{0.25} & 18.79 / 17.91 & 217.0 / 210.6 & \rankthree{0.445} / 0.536 & \rankthree{0.61} / \rankthree{0.39} & -- & -- & -- & -- \\
    PolGS~\cite{polgs}                     & \checkmark & \checkmark &  & 22.03 / 25.18 & 75.3 / 60.2 & -- & -- & 19.81 / 21.18 & \ranktwo{59.7} / \rankthree{61.5} & -- & -- & -- & -- & -- & -- \\
    PhyGaP~\cite{phygap2026}               & \checkmark & \checkmark &  & 23.63 / \rankone{30.04} & 70.3 / \ranktwo{32.4} & -- & -- & 20.44 / 25.64 & 86.4 / 65.0 & -- & -- & -- & -- & -- & -- \\
    \midrule
    PhyGaP+M                               & \checkmark & \checkmark &  & \rankthree{26.44} / \ranktwo{30.00} & \ranktwo{46.5} / \rankone{31.0} & \rankthree{0.428} / \rankthree{0.236} & \rankthree{0.75} / \ranktwo{0.93} & 21.35 / 25.68 & 89.2 / 65.3 & 0.609 / \rankthree{0.197} & 0.39 / \ranktwo{0.96} & -- & -- & -- & -- \\
    WiGS ($\mathcal{L}_{\mathrm{wifi}}$)   & \checkmark &  & \checkmark & 26.32 / \rankone{30.04} & \rankthree{60.8} / 48.9 & \ranktwo{0.182} / \ranktwo{0.144} & \ranktwo{0.96} / \rankone{1.00} & \ranktwo{23.30} / \rankone{26.24} & 80.4 / 72.2 & \ranktwo{0.163} / \ranktwo{0.187} & \ranktwo{0.96} / \rankone{1.00} & -- & -- & -- & -- \\
    WiGS (full)                            & \checkmark & \checkmark & \checkmark & \rankone{26.68} / \ranktwo{30.00} & 61.5 / \rankthree{33.3} & \rankone{0.123} / \rankone{0.104} & \rankone{1.00} / \rankone{1.00} & 21.65 / 25.68 & 83.4 / 67.5 & \rankone{0.152} / \rankone{0.145} & \rankone{1.00} / \rankone{1.00} & -- & -- & -- & -- \\
    \bottomrule
  \end{tabular}%
  }
  \caption{\textbf{Novel view synthesis and material estimation for single objects.} Each cell reports the \emph{metal\,/\,ceramic} metrics. Acc. denotes the proportion of objects correctly classified using a threshold of $0.5$ on their mean per-Gaussian metalness. Among the original baselines, only GIR~\cite{gir}
explicitly estimates metalness. PhyGaP~\cite{phygap2026} trained under the room point light at the dark level is averaged over 13 successful objects. \ranknote}
  \label{tab:recon}
\end{table*}

\subsection{RF-Conditioned Polarimetric Supervision}
\label{sec:method_fusion}

When polarimetric measurements are available, we use
RF-derived material estimates and rendered metalness to
select where Stokes supervision is applied, as Stokes supervision may introduce conflicting material constraints on conductive surfaces.

\paragraph{Material-dependent gate.}
We apply two detached gates at the object and pixel levels.
The object-level gate uses the RF-weighted mean conductor score:
\begin{equation}
  \mrfbar =
  \frac{\sum_i q_i\,\mrf_i}{\sum_i q_i},
  \label{eq:sigma_bar}
\end{equation}
where $q_i$ is the RF confidence defined in \cref{eq:align}.
After an initial Wi-Fi warm-up, Stokes supervision is disabled
for objects with $\mrfbar>\tfrac12$.
The pixel-level gate uses the alpha-composited metalness
map $M(\mathbf{p})$ to exclude pixels classified as conductors. The resulting polarimetric loss is:
\begin{equation}
  \begin{aligned}
    \mathcal{L}_{\mathrm{pol}}
    &= \frac{\chi_{\mathrm{obj}}}{|\Omega|}
    \sum_{\mathbf{p}\in\Omega}
    \chi(\mathbf{p})\,e_{\mathrm{pol}}(\mathbf{p}),\\
    e_{\mathrm{pol}}(\mathbf{p})
    &= \sum_{j=1}^{2}
    |S_j(\mathbf{p})-\hat S_j(\mathbf{p})|,
  \end{aligned}
  \label{eq:gated_stokes}
\end{equation}
with
\begin{equation}
  \begin{aligned}
    \chi_{\mathrm{obj}} &=
    \begin{cases}
      1, & t<T_g,\\
      \mathbf{1}[\mrfbar\le\tfrac12], & t\ge T_g,
    \end{cases}\\
    \chi(\mathbf{p})
    &= \mathbf{1}[M(\mathbf{p})\le\tfrac12],
  \end{aligned}
  \label{eq:stokes_gates}
\end{equation}
where $\Omega$ is the image domain and $T_g$ marks the end
of the Wi-Fi warm-up.
Both gates are detached from gradient computation. With metalness initialized to $\tfrac12$, the pixel-level
gate initially allows Stokes supervision, which is
progressively excluded from pixels identified as conductors.
The object-level gate takes precedence whenever it is active,
while RGB supervision remains active for all materials.

\subsection{Training Objective}
\label{sec:method_loss}
The overall training objective combines photometric, polarimetric, Wi-Fi, RF-guided material alignment, and geometric regularization terms:
\begin{equation}
  \begin{aligned}
  \mathcal{L} ={}&
  \underbrace{\mathcal{L}_{1} + \lambda_{\mathrm{D}}\,\mathcal{L}_{\mathrm{D\text{-}SSIM}}}_{\text{photometric}}
  + \underbrace{\lambda_{\mathrm{s}}\,\mathcal{L}_{\mathrm{pol}}}_{\text{polarimetric, gated}}
  + \underbrace{\lambda_{\mathrm{w}}\,\mathcal{L}_{\mathrm{wifi}}}_{\text{Wi-Fi}}\\
  &+ \underbrace{\lambda_{\mathrm{a}}\,\mathcal{L}_{\mathrm{align}}}_{\text{RF-guided material alignment}}
  + \underbrace{\lambda_{\mathrm{g}}\,\mathcal{L}_{\mathrm{geo}}}_{\text{geometric regularizers}},
  \end{aligned}
  \label{eq:total_loss}
\end{equation}
The photometric loss compares the rendered $S_0$ with the captured intensity, while $\mathcal{L}_{\mathrm{geo}}$ includes normal-consistency, normal-smoothness, $\ell_2$ mask, and opacity regularization, each with its own weight. The polarimetric term is applied only when Stokes measurements are available.

The Wi-Fi and alignment losses are activated at iteration $T_{\mathrm{w}}$, after an initial stage of geometry reconstruction. The object-level polarimetric gate is enabled after a short Wi-Fi warm-up. The alignment loss remains active until iteration $T_m$, when metalness $\mv$ is frozen and the global
edge tint $\mathbf{g}$ is initialized from the opacity-weighted
albedo of metallic surfels and kept fixed. The Wi-Fi loss continues to refine the RF conductor scores $\mrf$ for the remaining training. 

\section{Experiments}
\label{sec:experiments}
\label{sec:exp_setup}
\subsection{Setup}
\paragraph{Datasets.}
\emph{Synthetic material dataset.}
Since no existing dataset jointly provides multi-view
polarimetric images, Wi-Fi measurements, and ground-truth material
labels, we construct a synthetic dataset of 17 mesh assets from
3DReflecNet~\cite{liang20263dreflecnet}. The dataset includes objects of varying geometric complexity,
such as alarm clocks, bottles, brushes, flutes, gavels,
guitars, harps, piggy banks, tape, telephones, and violins. Of these, 14 are single-object meshes, each rendered separately
with aluminum and glazed ceramic materials in two base colors
(beige and blue).
Scenes are rendered under studio environment lighting or a room
point light, each at normal and dark ($1/8$) intensity with
fixed sensor exposure.
We additionally construct six mixed-material scenes:
three by duplicating selected single-object meshes into
aluminum and ceramic instances, and three using the remaining
meshes that originally contain two distinct objects.
Each scene has 36 camera views (31 training and 5 held out)
and 32 simulated Wi-Fi links.
Relighting is evaluated at held-out views under four unseen
environment maps and a displaced point light. \emph{SMVP3D and RMVP3D.}
Following PhyGaP~\cite{phygap2026}, we evaluate SMVP3D
(david, snail, squirrel) and RMVP3D
(BALL, DOG, FROG)~\cite{nersp2024}.
These datasets lack RF measurements, so we assign
glazed-ceramic RF properties to their meshes and simulate
Wi-Fi observations in our setup.

\paragraph{Evaluation metrics.}
\emph{Reconstruction.}
We report PSNR on held-out views and cosine distance
(CosD, $\times 10^3$) between rendered and ground-truth normals.
\emph{Material.}
On single objects we evaluate per-Gaussian metalness mean absolute error
($\mv$-MAE) and object-level material classification accuracy
(Acc.), the share of objects whose mean predicted metalness falls on the correct side of $0.5$.
On mixed-material scenes we report the same accuracy for each instance, computed from the rendered metalness inside the instance, and discriminability (Disc.), the difference
in mean predicted metalness between the aluminum and the ceramic instance. \emph{Relighting.}
We report PSNR under the displaced point light and averaged
over four held-out environment maps.
Aluminum and ceramic results are reported separately.

\paragraph{Baselines.}
We compare against six methods.
\emph{RGB:}
Ref-Gaussian~\cite{refgaussian2025}, which uses surfel-based
deferred shading with illumination-dependent appearance fitting;
IRGS~\cite{irgs}, which models inter-reflections through Gaussian
ray tracing; and GIR~\cite{gir}, a Gaussian inverse renderer
supporting relighting.
IRGS++~\cite{irgspp2026} is excluded due to unavailable public code.
\emph{RGB + polarization:}
PolGS~\cite{polgs}, PhyGaP~\cite{phygap2026} in its original
dielectric formulation, and NeISF++~\cite{neisfpp2025} on studio environmental map,
which additionally requires known conductor/dielectric masks
(denoted by $\dagger$).
Ref-Gaussian and PolGS are excluded from relighting as their released implementations do not support the
required configurations.
\emph{WiGS variants:}
PhyGaP+M extends PhyGaP with our renderer without Wi-Fi.
WiGS ($\mathcal{L}_{\mathrm{wifi}}$) uses RGB and Wi-Fi
without polarization, and WiGS (full) uses all three modalities.

\paragraph{Implementation details.} Ref-Gaussian, GIR, PolGS, PhyGaP, and WiGS are trained for
30k iterations.
IRGS follows a two-stage schedule of 50k and 20k iterations,
while NeISF++ uses 20 epochs for each of its two stages.
WiGS activates the Wi-Fi and alignment losses at 5k iterations,
after initial geometry reconstruction, and freezes metalness
at 15k iterations.
We use $\lambda_{\mathrm{D}}=0.2$, $\lambda_{\mathrm{s}}=10$,
$\lambda_{\mathrm{w}}=0.1$, and $\lambda_{\mathrm{a}}=1$. 
For mixed-material scenes, surfels are assigned to instances
by multi-view mask voting with depth-based visibility,
using nearest labeled neighbors for unlabeled surfels.
RF conductor scores are pooled per instance for Wi-Fi
prediction and optical alignment.
Stokes supervision is disabled globally only if all
instances are conductors; otherwise, the pixel-level gate
excludes conducting regions.
Single-object scenes retain independent per-surfel RF scores.
Further details are provided in the Supplementary Material.

\subsection{Results and Discussions}
\label{sec:results}

\paragraph{Novel-View Synthesis and Relighting.}
\label{sec:exp_relight}

\begin{figure}[t]
  \centering
  \includegraphics[width=\linewidth]{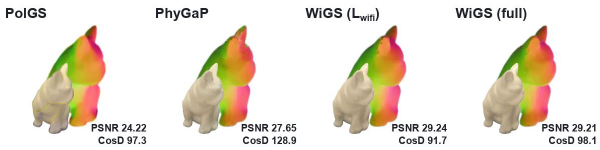}
  \caption{ \textbf{Novel-view synthesis on RMVP3D DOG.}
Rendered RGB images and estimated normals at a held-out view}
  \label{fig:public}
\end{figure}

Qualitative NVS results are shown in \cref{fig:qual}(a).
On SMVP3D and RMVP3D, WiGS achieves 25.07 and
26.41\,dB, respectively. \cref{fig:public} further
shows reconstructed views and estimated normals on
RMVP3D DOG. \cref{tab:recon} reports novel-view synthesis and reconstruction
accuracy under the training illumination.
Both RGB-based and polarimetric methods achieve strong NVS
performance. Under normal studio lighting, Ref-Gaussian
reaches 28.23\,dB on aluminum, and PhyGaP reaches
30.27\,dB on ceramic. WiGS achieves 25.69 and
30.00\,dB on the two materials, respectively.
However, reproducing the observed appearance does not
necessarily resolve the underlying material ambiguity,
as illustrated by the different material estimates in
\cref{fig:qual}(c).

Novel illumination exposes material ambiguity. In \cref{tab:relight}, WiGS achieves
the highest mean relighting PSNR under both displaced
point and unseen environment lighting (18.01 and 18.72\,dB at the normal training light level).
Under environment relighting, WiGS performs similarly
to IRGS on aluminum (16.31 and 16.29\,dB),
while achieving competitive results on ceramic
(21.13\,dB \vs 21.21\,dB of PhyGaP).
As shown in \cref{fig:qual}(b), WiGS produces
plausible material-dependent reflections at novel views
under diverse unseen environment maps.
Even under dark training illumination, WiGS maintains
the highest mean relighting PSNR of 15.79 and
16.29\,dB for point and environment lighting.
These results highlight the importance of resolving
material ambiguity for relighting beyond the
training illumination.

\begin{table}[t]
  \centering
  \small
  \setlength{\tabcolsep}{3pt}
  \resizebox{0.8\linewidth}{!}{%
  \begin{tabular}{l ccc ccc}
    \toprule
    & \multicolumn{3}{c}{Displaced point light} & \multicolumn{3}{c}{Environment maps} \\
    \cmidrule(lr){2-4}\cmidrule(lr){5-7}
    Method & Metal & Ceramic & Mean & Metal & Ceramic & Mean \\
    \midrule
    \multicolumn{7}{l}{\textit{Trained at the normal light level}} \\
    IRGS~\cite{irgs}                       & \rankone{16.32} & 14.44 & 15.38 & \rankthree{16.29} & 15.13 & 15.71 \\
    GIR~\cite{gir}                         & 14.04 & 11.01 & 12.52 & 14.02 & 12.57 & 13.29 \\
    PhyGaP~\cite{phygap2026}               & 13.68 & \ranktwo{20.20} & \ranktwo{16.94} & 14.85 & \ranktwo{21.21} & \ranktwo{18.03} \\
    NeISF++~\cite{neisfpp2025}$^\dagger$   & -- & -- & -- & 13.92 & 12.19 & 13.05 \\
    PhyGaP+M                               & 13.01 & \rankone{20.44} & 16.72 & 13.99 & \rankone{21.47} & \rankthree{17.73} \\
    WiGS ($\mathcal{L}_{\mathrm{wifi}}$)   & \ranktwo{15.95} & 17.73 & \rankthree{16.84} & \rankone{16.34} & 18.69 & 17.52 \\
    WiGS (full)                            & \rankthree{15.86} & \rankthree{20.15} & \rankone{18.01} & \ranktwo{16.31} & \rankthree{21.13} & \rankone{18.72} \\
    \midrule
    \multicolumn{7}{l}{\textit{Trained at the dark light level}} \\
    IRGS~\cite{irgs}                       & \rankone{15.79} & 13.35 & 14.57 & \rankone{15.77} & 14.12 & 14.94 \\
    GIR~\cite{gir}                         & 13.48 & 10.29 & 11.89 & 13.81 & 11.78 & 12.79 \\
    PhyGaP~\cite{phygap2026}               & 14.20 & \rankthree{16.17} & \rankthree{15.18} & \rankthree{14.77} & \rankthree{16.61} & \rankthree{15.69} \\
    
    PhyGaP+M                               & 13.71 & \rankone{17.41} & \ranktwo{15.56} & 14.30 & \rankone{18.25} & \ranktwo{16.28} \\
    WiGS ($\mathcal{L}_{\mathrm{wifi}}$)   & \ranktwo{14.62} & 14.75 & 14.68 & \ranktwo{14.80} & 15.15 & 14.97 \\
    WiGS (full)                            & \rankthree{14.45} & \ranktwo{17.13} & \rankone{15.79} & 14.71 & \ranktwo{17.86} & \rankone{16.29} \\
    \bottomrule
  \end{tabular}%
  }
  \caption{\textbf{Relighting PSNR on held-out views for models trained under the studio environment map.} Baselines without a point-light model use their environment-map approximation of the displaced light; NeISF++ is evaluated under the environment maps at normal light level only. \ranknote}
  \label{tab:relight}
\end{table}

\paragraph{Material Estimation and Robustness.}
\label{sec:exp_recon}

As shown in \cref{tab:recon}, under normal studio lighting, WiGS (full) achieves
an $\mv$-MAE of 0.119/0.060 (aluminum/ceramic),
substantially lower than PhyGaP+M (0.342/0.137)
and GIR (0.321/0.522).
WiGS achieves the highest material discriminability
of 0.82, whereas PhyGaP+M and GIR reach 0.60 and 0.16.
As illustrated in \cref{fig:qual}(c), WiGS produces
more consistent conductor--dielectric separation.
Adding gated polarization further reduces ceramic
$\mv$-MAE, demonstrating the
complementary benefits of RF and polarimetric supervision. Under dark studio lighting, WiGS maintains an
$\mv$-MAE of 0.148/0.098 and discriminability of 0.76, while PhyGaP+M reaches 0.415/0.131 and 0.48. Similar improvements are also observed under room point lighting. In mixed-material scenes (\cref{tab:twin}), WiGS (full) achieves discriminability scores of 0.69 under studio environment lighting and 0.64 under room point lighting. PhyGaP+M scores 0.28 and 0.24, respectively. These results show robust material discrimination by WiGS under limited illumination.

\begin{table}[t]
  \centering
  \small
  \setlength{\tabcolsep}{3pt}
  \resizebox{\columnwidth}{!}{%
  \begin{tabular}{l ccc|ccc}
    \toprule
    & \multicolumn{3}{c|}{Studio environment map} & \multicolumn{3}{c}{Room point light} \\
    \cmidrule(lr){2-4}\cmidrule(lr){5-7}
    Method & PSNR$\uparrow$ & Acc.$\uparrow$ & Disc.$\uparrow$ & PSNR$\uparrow$ & Acc.$\uparrow$ & Disc.$\uparrow$ \\
    \midrule
    Ref-Gaussian~\cite{refgaussian2025}    & \rankone{27.16} / \rankthree{30.35} & -- & -- & \rankone{26.41} / 29.52 & -- & -- \\
    IRGS~\cite{irgs}                       & 20.77 / 26.38 & -- & -- & 23.45 / 26.85 & -- & -- \\
    GIR~\cite{gir}                         & 16.21 / 16.85 & \ranktwo{0.92} / \rankthree{0.50} & \rankthree{0.12} & 17.31 / 16.86 & \rankthree{0.50} / \rankthree{0.58} & \rankthree{0.05} \\
    PolGS~\cite{polgs}                     & 20.22 / 24.29 & -- & -- & 21.77 / 25.23 & -- & -- \\
    PhyGaP~\cite{phygap2026}               & 21.86 / \ranktwo{30.46} & -- & -- & 23.90 / \rankone{30.22} & -- & -- \\
    \midrule
    PhyGaP+M                               & \rankthree{23.26} / 29.98 & \rankthree{0.42} / \rankone{1.00} & \ranktwo{0.28} & \rankthree{25.63} / \ranktwo{30.17} & \ranktwo{0.67} / \ranktwo{0.83} & \ranktwo{0.24} \\
    WiGS (full)                            & \ranktwo{24.75} / \rankone{30.56} & \rankone{1.00} / \ranktwo{0.92} & \rankone{0.69} & \ranktwo{25.93} / \rankthree{29.82} & \rankone{1.00} / \rankone{0.92} & \rankone{0.64} \\
    \bottomrule
  \end{tabular}%
  }
  \caption{\textbf{Novel view synthesis and material estimation under mixed-material scenes.} Each contains aluminum instance\,/\,the ceramic instance in \textit{beige} color, trained at the \textit{normal} light level. Acc. is the fraction of instances correctly classified by rendered metalness at a threshold of $0.5$. \ranknote}
  \label{tab:twin}
\end{table}

\paragraph{Ablation.}
\label{sec:exp_ablation}
\begin{table}[t]
  \centering
  \small
  \setlength{\tabcolsep}{3.5pt}
  \resizebox{\columnwidth}{!}{%
  \begin{tabular}{l cccc ccc ccc c}
    \toprule
    & \multicolumn{4}{c}{Components} & \multicolumn{3}{c}{Metal} & \multicolumn{3}{c}{Ceramic} & \\
    \cmidrule(lr){2-5}\cmidrule(lr){6-8}\cmidrule(lr){9-11}
    & RF$\rightarrow$ & Bounds & Pol. & Gate & PSNR$\uparrow$ & CosD$\downarrow$ & Relight$\uparrow$ & PSNR$\uparrow$ & CosD$\downarrow$ & Relight$\uparrow$ & Disc.$\uparrow$ \\
    \midrule
    (a)                                    & $\mv$ &  &  &  & 25.82 & 59.4 & \ranktwo{16.02} & 28.92 & 56.9 & 15.93 & 0.52 \\
    (b)                                    & $\mv$ & \checkmark &  &  & \ranktwo{25.96} & \ranktwo{57.2} & 15.92 & 28.95 & \rankthree{53.9} & \rankthree{18.07} & \rankthree{0.76} \\
    (c)                                    & $\mrf$ &  &  &  & \rankthree{25.91} & 58.8 & \rankone{16.04} & 28.89 & 56.2 & 14.76 & 0.39 \\
    (d)                                    & $\mrf$ & \checkmark &  &  & \rankone{26.13} & \rankthree{57.5} & \rankthree{15.95} & \rankthree{29.11} & 55.4 & 17.73 & 0.73 \\
    (e)                                    & $\mrf$ & \checkmark & \checkmark &  & 25.22 & \rankone{52.6} & 12.55 & \ranktwo{29.95} & \ranktwo{37.3} & \rankone{20.27} & \rankone{0.83} \\
    (f)                                    & $\mrf$ & \checkmark & \checkmark & \checkmark & 25.69 & 60.7 & 15.86 & \rankone{30.00} & \rankone{34.3} & \ranktwo{20.15} & \ranktwo{0.82} \\
    \bottomrule
  \end{tabular}}
  \caption{\textbf{Component ablation} on \emph{Material-twin}, trained under the studio environment map at the normal light level, averaged over the 14 objects and two colors. (a) RGB with the Wi-Fi loss acting on $\mv$ directly; (b) adds the material bounds; (c) the Wi-Fi loss acts on a soft-linked score $\mrf$ instead; (d) WiGS ($\mathcal{L}_{\mathrm{wifi}}$): adds the material bounds; (e) adds Stokes supervision, without the gate; (f) WiGS (full): adds the RF-conditioned gate. }
  \label{tab:ablation}
\end{table}

\cref{tab:ablation} shows the impact of RF material
constraints and polarimetric gating.
Adding material bounds improves ceramic
relighting by over 2\,dB under both coupling strategies
and increases material discriminability.
Direct and separate RF supervision achieve similar
performance, suggesting that physical constraints
matter more than the coupling choice.
However, separate RF scores provide independent material
evidence for controlling polarimetric supervision.
Adding ungated Stokes supervision improves ceramic
reconstruction and relighting but substantially degrades
aluminum relighting, revealing conflicting polarimetric
constraints on conductors.
RF-conditioned gating restores 3.31\,dB in aluminum
relighting while retaining nearly all the ceramic improvement,
at the cost of reduced aluminum normal accuracy.
This trade-off highlights the role of RF evidence in balancing
polarimetric supervision across conductors and dielectrics.

\section{Conclusion}
\label{sec:conclusion}
We presented WiGS, a Gaussian inverse rendering method combining conductor-aware rendering, Wi-Fi material constraints, and RF-gated polarimetric supervision. Wi-Fi reduces material ambiguity under limited illumination, and adaptive Stokes supervision improves dielectric reconstruction. Experiments demonstrate improved material estimation and balanced relighting under novel point and environment lighting, with competitive novel-view synthesis quality.

\section*{LLM Usage Statement}
\label{sec:llm_usage}

Large language models (LLMs) were used to assist with writing and editing, related work and citation management, code development and implementation, experimental design and analysis, figure preparation, and research ideation and interpretation. LLMs also assisted with synthetic data generation, dataset creation, and annotation by writing portions of the code and executing commands.

{
    \small
    \bibliographystyle{ieeenat_fullname}
    \bibliography{main}
}

\clearpage
\appendix
\setcounter{table}{0}
\setcounter{figure}{0}
\setcounter{equation}{0}
\renewcommand{\thetable}{S\arabic{table}}
\renewcommand{\thefigure}{S\arabic{figure}}
\renewcommand{\theequation}{S\arabic{equation}}
\renewcommand{\theHtable}{supp.\arabic{table}}
\renewcommand{\theHfigure}{supp.\arabic{figure}}
\renewcommand{\theHequation}{supp.\arabic{equation}}
\maketitlesupplementary
This supplementary material contains:
\begin{itemize}[leftmargin=*,itemsep=0pt,topsep=2pt]
  \item \cref{sec:supp_renderer_scope}. \textbf{Discussions and Limitations.} Discusses real-world RF observations and layered materials.
  \item \cref{sec:supp_sim}. \textbf{Simulation Details.} Describes the scene setup, camera and sensor simulation, relighting targets, and Wi-Fi simulation.
  \item \cref{sec:supp_inventory}. \textbf{Dataset and Scene Inventory.} Lists the single-object material twins, mixed-material scenes, and additional objects.
  \item \cref{sec:supp_rffeas}. \textbf{Choice and Recoverability of Wi-Fi Measurements.} Compares candidate measurements, tests recovery from simulated channels, and reports the commodity Wi-Fi tabletop pilot.
  \item \cref{sec:supp_render}. \textbf{Rendering Details.} Describes conductor Fresnel parameters, shading, direct and indirect illumination, and polarization conventions.
  \item \cref{sec:supp_wifi}. \textbf{Wi-Fi Forward Model Details.} Describes facet weights, Fresnel reflectance, material parameters, per-link observations, and the loss.
  \item \cref{sec:supp_impl}. \textbf{Training and Implementation Details.} Lists training schedules, loss weights, multi-instance handling, and renderer settings for the compared methods.
  \item \cref{sec:supp_results}. \textbf{Additional Results.} Reports additional reconstruction and relighting results, material discrimination, and controlled renderer evaluations.
\end{itemize}

\section{Discussions and Limitations}
\label{sec:supp_renderer_scope}

\paragraph{Coatings and layered materials.}
WiGS uses the RF conductor score to constrain optical metalness, which assumes that the material governing the RF response is consistent with the visible surface material. For a coated object, the outer layer can dominate visible appearance while the RF response can also depend on the substrate, depending on the coating thickness and electromagnetic properties. For example, a painted metal object can appear dielectric in RGB while retaining an RF response influenced by its conductive substrate. In this case, RF alignment can bias the optical metalness estimate, and RF-conditioned gating can suppress useful optical polarization cues. WiGS can represent objects with different exposed materials in the same scene, but does not model layered objects whose outer coating differs from the underlying substrate.

\paragraph{RF measurements for the forward model.}
WiGS is evaluated in an idealized simulation setting in which object-associated scattered power can be isolated directly from simulated propagation paths. To assess which RF measurements could serve as inputs to the forward model, we compare total received power, the ratio of object-present to empty-room power, normalized object-power shares, power estimates from background subtraction and delay gating, and the degree of polarization (DoP). We also test whether channel-derived power estimates preserve the material contrast of the isolated scattered power (\cref{sec:supp_rffeas}). To investigate the sim-to-real gap, we used commodity Wi-Fi in a controlled tabletop pilot to measure CSI for a stainless-steel mug and a similarly shaped ceramic mug (\cref{sec:supp_rffeas}). For one MIMO spatial-channel component, the RMS difference between the two mugs' background-corrected log-magnitude spectra exceeded the difference between repeat measurements of either mug. Nevertheless, extracting the per-link scattered-power input from measured channels and using it for end-to-end reconstruction remain open challenges.

\section{Simulation Details}
\label{sec:supp_sim}

\begin{figure}[t]
  \centering
  \includegraphics[width=\columnwidth]{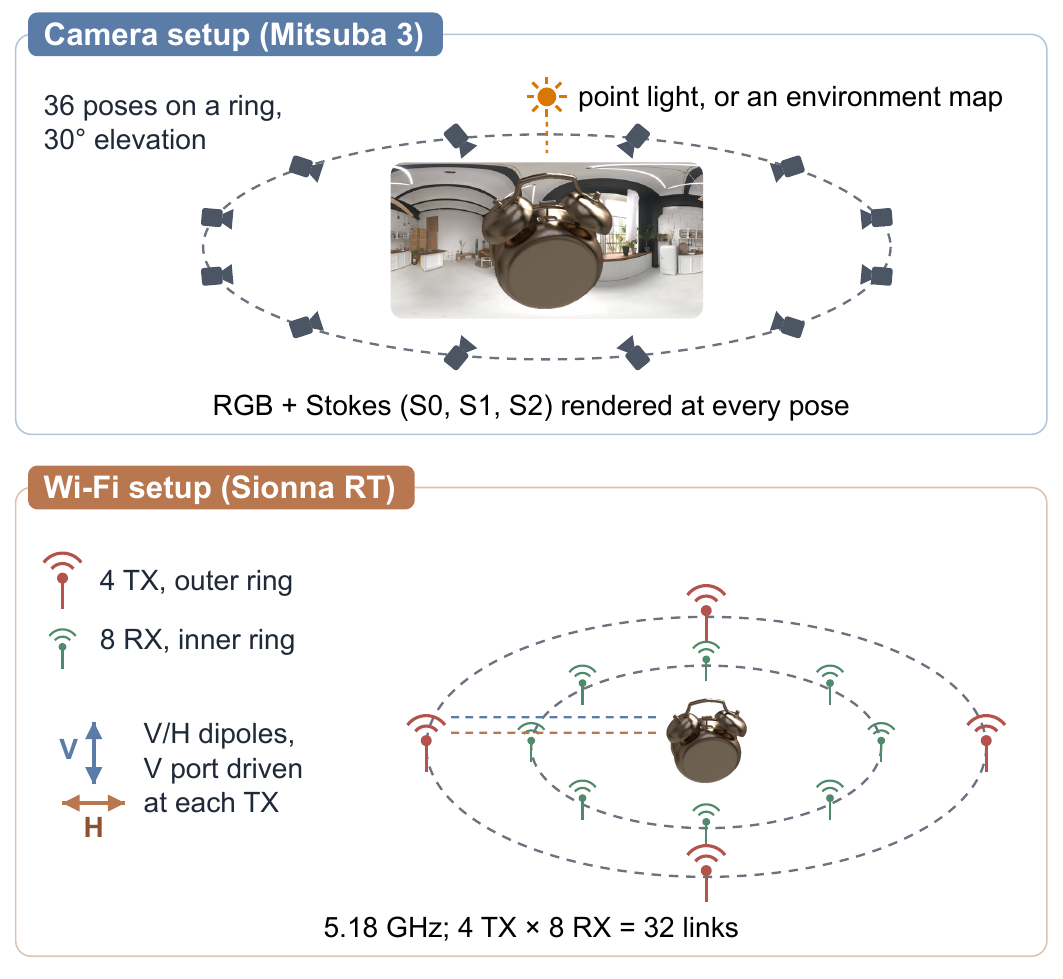}
  \caption{\textbf{Simulation setup.} Top: 36 cameras on a ring at $30^\circ$ elevation around the object, with either overhead point lighting (inside a closed room) or environment-map lighting; RGB and the Stokes components $S_0$, $S_1$, $S_2$ are rendered at every pose with Mitsuba~3~\cite{mitsuba3}. Bottom: four transmitters outside a ring of eight receivers at the object's height. Sionna~RT~\cite{sionnart2023} traces the $4\times8$ links at $5.18$\,GHz.}
  \label{fig:setup}
\end{figure}

\paragraph{Scene.}
\Cref{fig:setup} sketches both simulations.
Each object is placed on the floor of a closed room with diffuse walls of albedo $0.30$.
In the point-light setting, a single isotropic emitter sits above the object. At the normal light level, we set the point-light intensity so that the peak sensor response in the brightest scene reaches the sensor's full-well capacity.
For training under environment lighting, we render the object without the room. We use the \texttt{studio} HDRI from PhyGaP~\cite{phygap2026}. We scale the HDRI to match the foreground brightness of the point-light renders.
The environment maps are oriented with their zenith along the scene's up axis.
For point-light training, we keep the room in the light transport so that light reflected from its walls reaches the object, and mask the background to black. We render all relighting targets without the room.

\paragraph{Cameras and polarimetric rendering.}
36 cameras lie on a ring at $30^\circ$ elevation, at a radius chosen so that the object fills half the frame, with a $40^\circ$ field of view at $800\times600$ pixels and 256 samples per pixel.
We render RGB images and Stokes vectors from the same camera poses using Mitsuba's standard and polarized path tracers, respectively. For methods with polarization supervision, we use the first Stokes component $S_0$ as the photometric target to keep intensity and polarization consistent. Methods without polarization supervision use the RGB images as photometric targets.
Mitsuba's polarized renderer computes the ground-truth Stokes vectors using the Fresnel equations, with measured complex refractive indices for conductors and real refractive indices for dielectrics.
The Stokes reference frame is the horizontal axis perpendicular to each view ray. The same convention is used by the renderer of the main paper.

\paragraph{Sensor model and light levels.}
Light transport is linear in the emitter, so the dark level is derived from the normal-level render by scaling the radiance by $k=1/8$ and passing it through a fixed-exposure sensor: photoelectrons are drawn from a Poisson distribution with a full-well capacity of $10{,}000$\,e$^-$, Gaussian read noise with a standard deviation of $3$\,e$^-$ is added, and the result is quantized to 8 bits.
The polarizer camera is modeled as four photosites at $0^\circ$, $45^\circ$, $90^\circ$, and $135^\circ$, each with its own shot and read noise. And the measured Stokes vector is recombined from the four noisy intensities.
Evaluation uses the clean radiance at the same light level, so the metrics measure reconstruction error and not sensor noise.

\paragraph{Relighting targets.}
We render each held-out view without the room. We use a point light at a new position for point-light relighting. For environment relighting, we use four held-out maps. Belfast Sunset (Pure Sky) comes from Poly Haven~\cite{polyhaven_belfast_sunset}. The \texttt{wharf}, \texttt{museum}, and \texttt{christmas\_studio} maps come from PhyGaP~\cite{phygap2026}.
Predictions and targets are normalized by the same exposure, the 99th percentile of the target's foreground radiance, before the metrics are computed.

\paragraph{Wi-Fi simulation.}
Channel measurements are produced by Sionna~RT on the same room and object geometry.
Four transmitters and eight receivers are placed on a horizontal ring at the object's height; the receiver ring radius is proportional to the object's footprint and the transmitters sit further out.
Antennas are single dual-polarized dipoles; the transmitter is excited on its vertical port.
We trace each of the $4\times8=32$ links four times at $5.18$\,GHz with independent scattering phases.
Propagation includes line of sight, specular reflections up to depth three, and diffuse scattering from the object (scattering coefficient $0.4$); diffraction is disabled.
We use relative permittivity $\varepsilon_r=7$ and conductivity $\sigma=8\times10^{-3}$\,S/m for ceramic. This permittivity is close to the marble value in Table~3 of ITU-R P.2040-3~\cite{itu_p2040_3}. We model aluminum as a metal with $\sigma=3.8\times10^{7}$\,S/m. Table~3 lists $10^{7}$\,S/m for its generic metal category. For the walls, we use Sionna RT's ITU concrete material.
The per-link observation is the incoherent sum of the power of the diffuse-scattering paths with at least one vertex inside the object's bounding box; specular reflections off the object and paths that never touch it are excluded.
We trace the same room without the object, using the same transmitters, receivers, channels, and random seeds.
We divide the room surfaces into facets. To predict wall-scattered power, we evaluate the facet model from the main paper using the complex permittivity of concrete.
Then, we calibrate $G_{\mathrm{cal}}$ by taking the median log ratio of traced to predicted power over the strong links.
This value is only read once at the start of training.

\begin{table*}[t]
\centering
\small
\setlength{\tabcolsep}{7pt}
\begin{tabular}{@{}l c c c c c@{}}
\toprule
Quantity (per link) & Coherent & Al $-$ ceramic & Objects & Links (\%) & Offset (dB) \\
\midrule
\multicolumn{6}{@{}l}{\textbf{(a) 4 TX $\times$ 8 RX} (training layout): 11 objects, 80\,MHz unless stated} \\
Total received power & -- & $+0.01$ & 9/11 & 55 & -- \\
Object-present / empty-room power ratio & -- & $+0.01$ & 9/11 & 55 & -- \\
Normalized object-power share & -- & $-0.38$ & 2/11 & 38 & -- \\
Simulator-isolated object power (reference) & -- & $+6.21$ & 11/11 & 100 & 0 \\
Delay gating without subtraction, 1800\,MHz & \checkmark & $+0.01$ & 10/11 & 59 & 26.6 \\
Empty-room subtraction & \checkmark & $+3.25$ & 11/11 & 87 & 2.0 \\
Subtraction with delay gating, 20\,MHz & \checkmark & $+3.44$ & 11/11 & 84 & 2.7 \\
Subtraction with delay gating, 40\,MHz & \checkmark & $+3.48$ & 11/11 & 84 & 2.6 \\
Subtraction with delay gating, 80\,MHz & \checkmark & $+3.59$ & 11/11 & 86 & 1.8 \\
Subtraction with delay gating, 1800\,MHz & \checkmark & $+4.37$ & 11/11 & 91 & 0.5 \\
\midrule
\multicolumn{6}{@{}l}{\textbf{(b) Fewer links}: subsets of the layout in (a), 11 objects, 80\,MHz} \\
4 TX $\times$ 4 RX, simulator-isolated object power & -- & $+5.75$ & 11/11 & 100 & 0 \\
4 TX $\times$ 4 RX, subtraction with delay gating & \checkmark & $+3.99$ & 11/11 & 85 & 2.1 \\
2 TX $\times$ 4 RX, simulator-isolated object power & -- & $+5.58$ & 11/11 & 100 & 0 \\
2 TX $\times$ 4 RX, subtraction with delay gating & \checkmark & $+3.74$ & 11/11 & 85 & 3.3 \\
1 TX $\times$ 8 RX, simulator-isolated object power & -- & $+5.92$ & 11/11 & 100 & 0 \\
1 TX $\times$ 8 RX, subtraction with delay gating & \checkmark & $+3.83$ & 10.8/11 & 85 & 2.6 \\
1 TX $\times$ 4 RX, simulator-isolated object power & -- & $+5.63$ & 11/11 & 100 & 0 \\
1 TX $\times$ 4 RX, subtraction with delay gating & \checkmark & $+3.57$ & 10.9/11 & 86 & 3.6 \\
\midrule
\multicolumn{6}{@{}l}{\textbf{(c) Degree of polarization} of the object paths, on a 0--1 scale: 4 TX $\times$ 8 RX, 28 object--color pairs, 160\,MHz} \\
Finite-bandwidth DoP & -- & $0.000$ & 0/28 & 16 & -- \\
Path-resolved DoP & -- & $-0.006$ & 0/28 & 4 & -- \\
\bottomrule
\end{tabular}
\caption{\textbf{Wi-Fi measurements in simulation.} Al $-$ ceramic is the median per-link difference, aggregated over links and then objects (dB for power, 0--1 scale for DoP). Objects and Links report how often the aluminum value is higher. Offset is the median absolute difference from the simulator-isolated object power. Coherent estimates use the complex channel. In (b), we average across subsets of the same size. Four receivers are selected at alternating positions, and two transmitters at opposite positions.}
\label{tab:supp_rf_observables}
\end{table*}

\section{Dataset and Scene Inventory}
\label{sec:supp_inventory}
\paragraph{Additional objects.}
Two objects from the Mitsuba~3 scene gallery~\cite{mitsuba3} are rendered in the same 16 configurations as the Material-Twin dataset.
One of them has two parts: an outer shell that carries the metal/ceramic material axis and an inner core with a fixed velvet material, so that the material label is per part rather than per object.
Their results are reported separately from the main matrix.

\begin{figure*}[p]
  \centering
  \includegraphics[width=\textwidth,height=0.86\textheight,keepaspectratio]{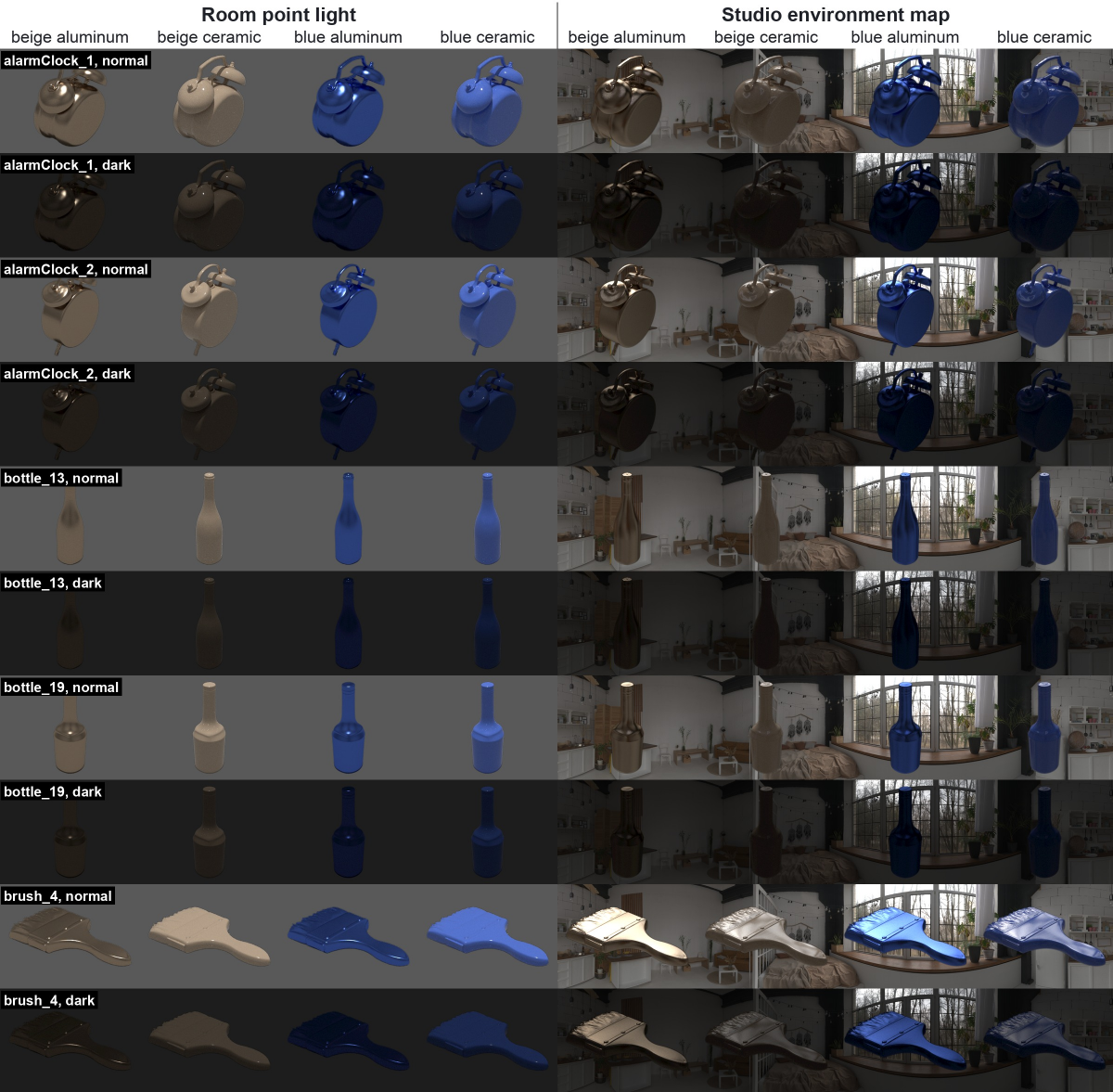}
  \caption{\textbf{Training captures of the single-object material twins (1/3)}: alarmClock\_1, alarmClock\_2, bottle\_13, bottle\_19, and brush\_4. Each object takes two rows, the normal light level and the dark light level, under the room point light (left) and the studio environment map (right), in beige and blue and as aluminum and ceramic. The environment map is shown behind the object at the same light level.}
  \label{fig:supp_dataset}
\end{figure*}

\begin{figure*}[p]
  \centering
  \includegraphics[width=\textwidth,height=0.86\textheight,keepaspectratio]{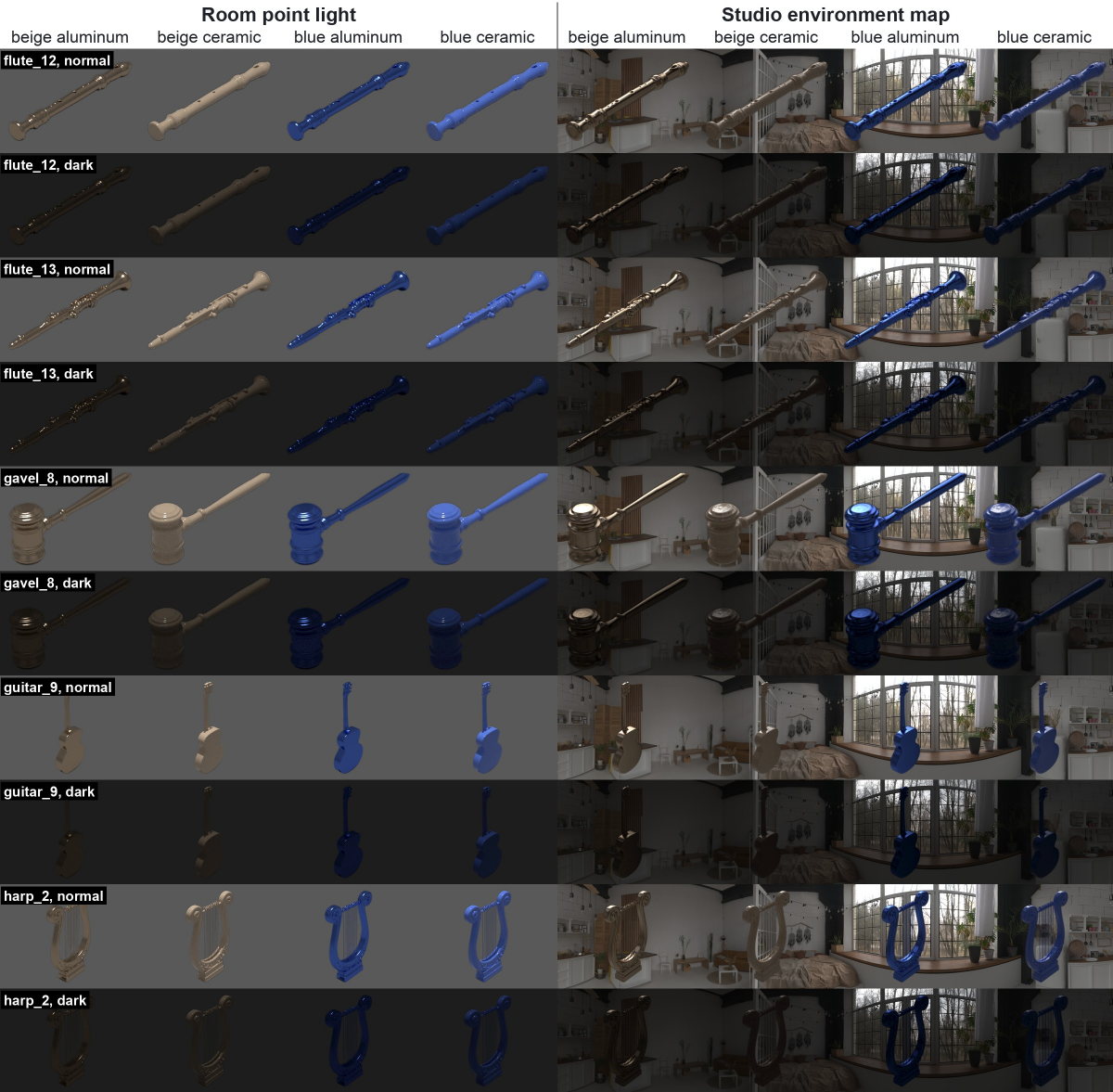}
  \caption{\textbf{Training captures of the single-object material twins (2/3)}: flute\_12, flute\_13, gavel\_8, guitar\_9, and harp\_2. Each object takes two rows, the normal light level and the dark light level, under the room point light (left) and the studio environment map (right), in beige and blue and as aluminum and ceramic. The environment map is shown behind the object at the same light level.}
  \label{fig:supp_dataset_2}
\end{figure*}

\begin{figure*}[p]
  \centering
  \includegraphics[width=\textwidth,height=0.86\textheight,keepaspectratio]{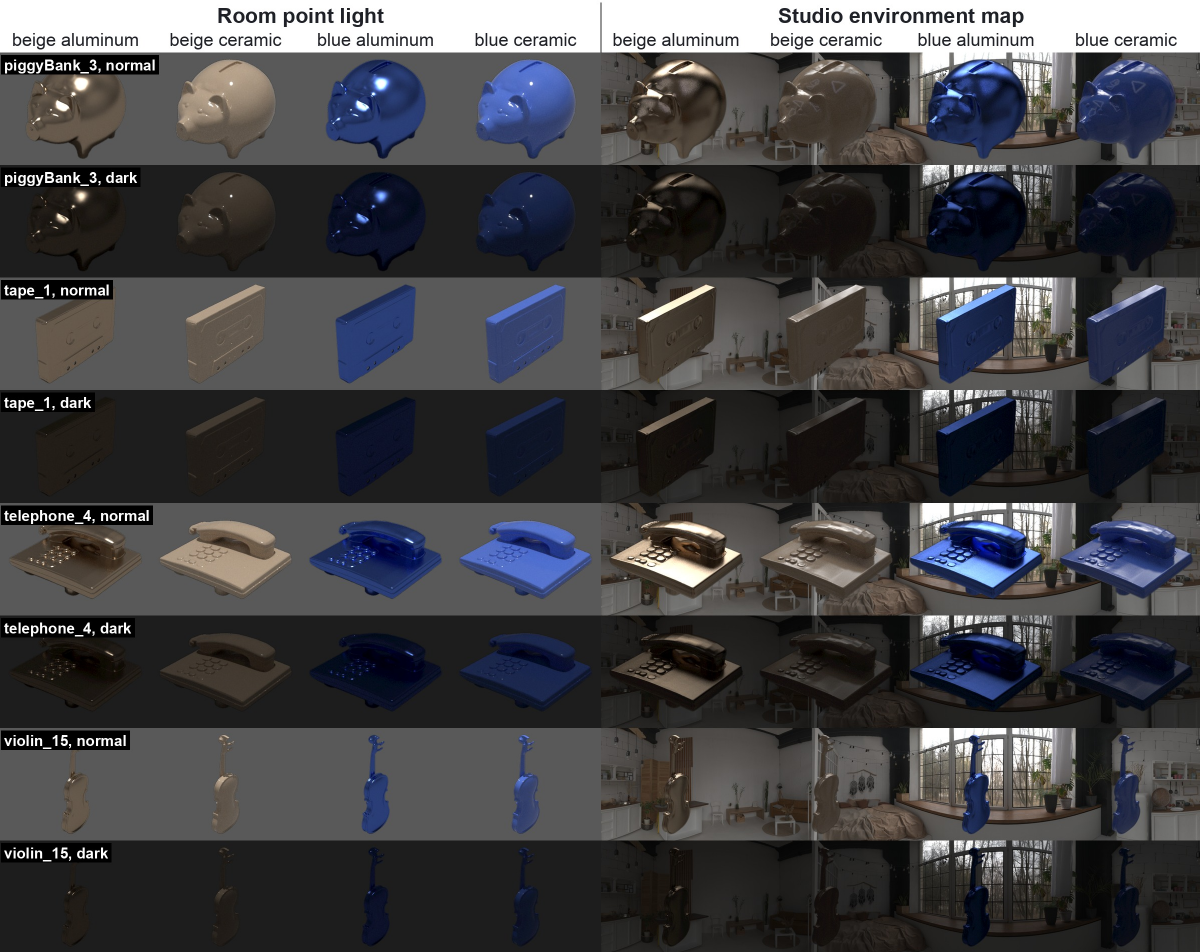}
  \caption{\textbf{Training captures of the single-object material twins (3/3)}: piggyBank\_3, tape\_1, telephone\_4, and violin\_15. Each object takes two rows, the normal light level and the dark light level, under the room point light (left) and the studio environment map (right), in beige and blue and as aluminum and ceramic. The environment map is shown behind the object at the same light level.}
  \label{fig:supp_dataset_3}
\end{figure*}

\paragraph{Single-object material twins (14 meshes).}
\Cref{fig:supp_dataset,fig:supp_dataset_2,fig:supp_dataset_3} show training captures of all 14 meshes. The captures are shown at the exposure used as input to every method. The dark-level inputs from training view 04 in \cref{fig:teaser} of the main paper combine exposure normalization ($8.1\times$ for the aluminum alarm clock and $16.6\times$ for the ceramic piggy bank) with an extra $4\times$ display gain, yielding total gains of about $32\times$ and $66\times$, respectively.
\texttt{alarmClock\_1}, \texttt{alarmClock\_2}, \texttt{bottle\_13}, \texttt{bottle\_19}, \texttt{brush\_4}, \texttt{flute\_12}, \texttt{flute\_13}, \texttt{gavel\_8}, \texttt{guitar\_9}, \texttt{harp\_2}, \texttt{piggyBank\_3}, \texttt{tape\_1}, \texttt{telephone\_4}, and \texttt{violin\_15}.

\begin{figure*}[p]
  \centering
  \includegraphics[width=\textwidth,height=0.86\textheight,keepaspectratio]{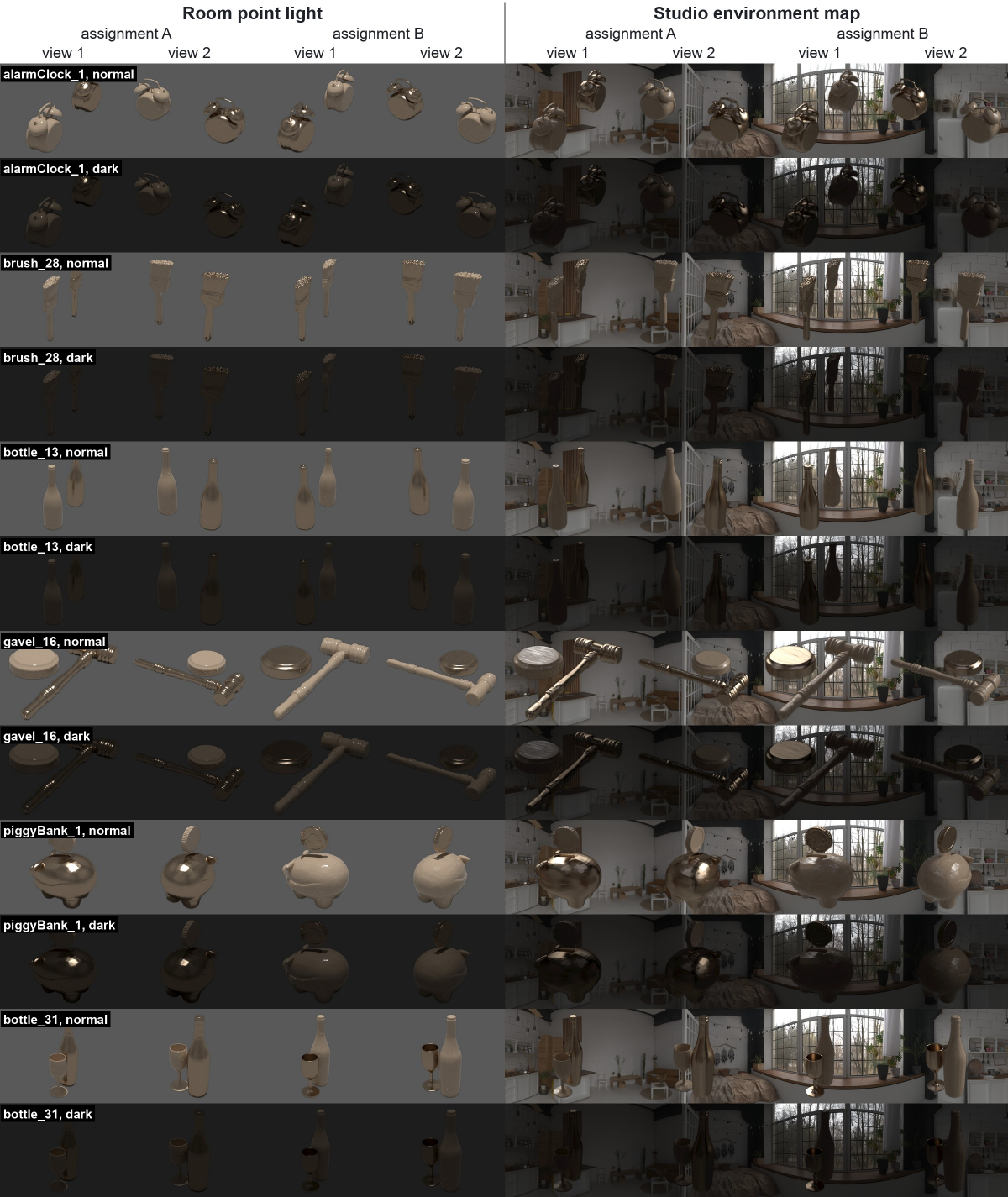}
  \caption{\textbf{Training captures of the mixed-material scenes}: the two-copy scenes alarmClock\_1, brush\_28, and bottle\_13, and the two-geometry scenes gavel\_16, piggyBank\_1, and bottle\_31, each with both aluminum/ceramic assignments (A, B) from two views, in the layout of \cref{fig:supp_dataset}.}
  \label{fig:supp_dataset_mixed}
\end{figure*}

\paragraph{Mixed-material scenes (six layouts).}
\Cref{fig:supp_dataset_mixed} shows training captures of all six layouts.
The two-copy scenes use \texttt{alarmClock\_1}, \texttt{brush\_28}, and \texttt{bottle\_13}. The two-geometry scenes use \texttt{gavel\_16}, \texttt{piggyBank\_1}, and \texttt{bottle\_31}. Each layout is evaluated with both aluminum/ceramic assignments, by swapping the materials across the two instances.


\section{Choice and Recoverability of Wi-Fi Measurements}
\label{sec:supp_rffeas}

The observed CSI differences from Wi-Fi may reflect not only material properties but also residual differences in object geometry, wall thickness, placement, environmental multipath, and hardware-dependent channel responses. We therefore compare different RF measurements under matched conditions in simulation and assess their practical relevance in a controlled tabletop Wi-Fi pilot.

\paragraph{Comparison of Wi-Fi measurements.}
We compare RF measurements for aluminum and ceramic versions of the same objects, with geometry, placement, and Tx--Rx links held fixed, as shown in \cref{tab:supp_rf_observables}. In the paired single-object tests, simulator-isolated power retained a clearer aluminum--ceramic contrast (6.2\,dB) than total received power or the ratio to empty-room power (0.01\,dB). The finite-bandwidth and path-resolved DoP comparisons likewise showed weaker material contrast than scattered power in the evaluated settings. Absolute scattered power retains a common change in reflectance across links. Dividing each link's power by the sum over links cancels a common multiplicative factor. The empty-room gain sets the scale of the forward model while preserving this amplitude cue. We average repeated power samples within each link. The bandwidth comparison tests how the selected power statistic changes with bandwidth for the same layout, and panel (b) repeats the comparison on subsets of the links. A comparison of full subcarrier CSI would require a separate estimator and evaluation.

\begin{table*}[!t]
  \centering
  \small
  \setlength{\tabcolsep}{5pt}
  \begin{tabular}{l l l l l l}
    \toprule
    Method & Representation & Light transport & Specular Fresnel & Polarization & Relighting \\
    \midrule
    Ref-Gaussian~\cite{refgaussian2025} & 2D surfels & split-sum, ray-traced reflections & Schlick & -- & -- \\
    IRGS~\cite{irgs} & 2D surfels & ray tracing & Schlick & -- & env.\ map \\
    GIR~\cite{gir} & 3D Gaussians & split-sum, SH indirect & Schlick & -- & env.\ map \\
    PolGS~\cite{polgs} & 3D Gaussians & cube-map reflection & dielectric, fixed $\eta$ & dielectric & -- \\
    PhyGaP~\cite{phygap2026} & 2D surfels & split-sum, mesh indirect & dielectric, per-surfel $\eta$ & dielectric & point, env.\ map \\
    NeISF++$^\dagger$~\cite{neisfpp2025} & neural SDF & neural incident-light field & polarimetric, mask input & conductor-aware & env.\ map \\
    WiGS (ours) & 2D surfels & split-sum, mesh indirect & metalness-unified & conductor-aware & point, env.\ map \\
    \bottomrule
  \end{tabular}
  \caption{\textbf{Renderers of the compared methods}, read from their public code.}
  \label{tab:supp_renderers}
\end{table*}

\paragraph{Recovery from simulated channels.} We run the recovery experiment on 11 objects from different categories in the Material-Twin dataset. We use simulator-isolated diffuse-scattering power as the reference. We sample the simulated complex channels every 2\,MHz in bands centered at 5.18\,GHz, and compare empty-room subtraction, subtraction followed by delay gating, and delay gating alone. For subtraction, we take the difference between the object-present and empty-room complex channels. To apply the gate, we taper the frequency samples with a Hann window and transform them to the delay domain. We set the delay bounds from the range of Tx--object--Rx path lengths allowed by the object's bounding sphere. We extend each bound outward by the inverse bandwidth. These bounds use scene geometry rather than simulator path delays.

In the 32-link layout (\cref{tab:supp_rf_observables}a), the simulator-isolated reference gives an aluminum--ceramic contrast of 6.21\,dB. Empty-room subtraction alone retains 3.25\,dB of contrast. Adding delay gating yields 3.44\,dB at 20\,MHz and 4.37\,dB at 1.8\,GHz. At 80\,MHz, gating after subtraction gives 3.59\,dB of contrast and a 1.8\,dB offset from the reference. Gating alone yields 0.01\,dB of contrast even at 1.8\,GHz. With 4 to 16 links at 80\,MHz, gating after subtraction yields 3.57--3.99\,dB of contrast (\cref{tab:supp_rf_observables}b). The offset rises from 1.8\,dB with 32 links to 3.6\,dB with 4 links. Object geometry affects which surfaces contribute to the scattered power on each link. Because Material-Twin includes objects with diverse geometries, we use four transmitter positions and eight receiver positions to sample the scattered response from a range of transmitter and receiver angles. Other antenna layouts are also worth considering.

\paragraph{Commodity Wi-Fi tabletop pilot.}
We alternated empty-scene measurements with measurements of a stainless-steel mug and a similarly shaped ceramic mug placed at the center of the same round table in a $3.4 \times 3.8$\,m room. Both mugs were approximately 8\,cm in diameter. The stainless-steel mug was about 0.7\,cm taller than the ceramic mug. We collected nine measurement segments: four empty-scene, two stainless-steel, and three ceramic. One ceramic segment was affected by a person walking in the room and was excluded from the analysis. We recorded $2 \times 2$ MIMO CSI using a GL-AXT1800 access point and a laptop-integrated Intel AX211 with PicoScenes~\cite{jiang2022picoscenes}. The access point used primary channel 36 (5.180\,GHz) and an 80\,MHz channel width. We computed changes in CSI log magnitude relative to a background baseline interpolated in time between adjacent empty-scene measurements.
For each entry of the $2 \times 2$ MIMO CSI matrix, we computed the RMS difference across subcarriers between the two mugs' mean background-corrected log-magnitude spectra. The differences were 3.556, 2.423, 1.494, and 3.323\,dB for entries 0 through 3, respectively, with the largest absolute differences at entries 0 and 3. For entry 1, the difference between the two mugs was 2.423\,dB. The repeat-measurement differences were smaller at 0.85\,dB for stainless steel and 0.68\,dB for ceramic.

\begin{figure}[!ht]
  \centering
  \includegraphics[width=\columnwidth]{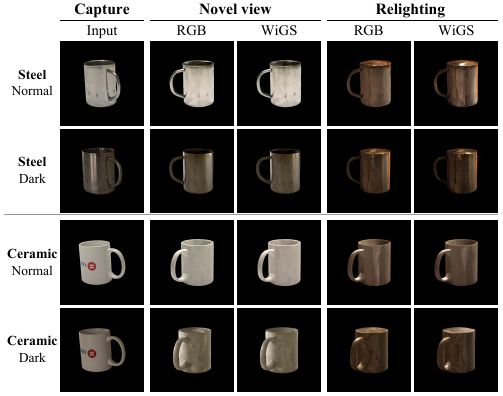}
  \caption{\textbf{Real mug captures.} Each row shows one input view, a novel view, and the same novel view relit under the \texttt{christmas\_studio} environment. RGB denotes the RGB-only baseline.}
  \label{fig:supp_real_mugs}
\end{figure}

\paragraph{Reconstruction from real captures.}
\Cref{fig:supp_real_mugs} compares RGB-only reconstruction and WiGS on a stainless-steel mug and a ceramic mug captured under normal and dark lighting. Both methods recover similar silhouettes in the novel views. Under relighting, WiGS produces a more localized highlight along the steel rim, most visibly for the normal-light capture. For the ceramic mug, both methods show surface irregularities in the dark setting.

\section{Rendering Details}
\label{sec:supp_render}

\paragraph{Parameterization.}
Each surfel stores its albedo as the zeroth-order spherical-harmonic coefficient passed through a sigmoid, its roughness through a sigmoid initialized at $0.1$, its dielectric index as $\eta=1.3+\mathrm{sigmoid}(\cdot)$, so that $\eta\in(1.3,2.3)$, initialized at $1.8$, and its metalness $\mv$ and RF score $\mrf$ through sigmoids initialized at $\tfrac12$.
The edge tint $\mathbf{g}$ is a single three-vector for the whole scene.

\paragraph{Conductor Fresnel parameters.}
Following Gulbrandsen~\cite{gulbrandsen2014}, the normal-incidence reflectance $\mathbf{a}$, clamped to at most $0.99$, and the edge tint $\mathbf{g}$ are mapped per color channel to the complex index $n+j\kappa$:
\begin{equation}
  \begin{aligned}
    n_{\min} &= \frac{1-\mathbf{a}}{1+\mathbf{a}},
    \qquad
    n_{\max} = \frac{1+\sqrt{\mathbf{a}}}{1-\sqrt{\mathbf{a}}},\\
    n &= \mathbf{g}\,n_{\min}+(1-\mathbf{g})\,n_{\max},\\
    \kappa &= \sqrt{
      \frac{\mathbf{a}(n+1)^2-(n-1)^2}{1-\mathbf{a}}
    }.
  \end{aligned}
  \label{eq:gulbrandsen}
\end{equation}
We initialize the global edge tint $\mathbf{g}$ to the opacity-weighted mean albedo of surfels with $\mv>\tfrac12$, and clamp the result to $[0.01,0.99]$. The training schedule is given in \cref{sec:supp_impl}.
The RGB branch uses $F_0^{\mathrm{c}}=\mathbf{a}$ and does not depend on $\mathbf{g}$; $\mathbf{g}$ enters only the conductor Fresnel coefficients of the polarimetric branch (\cref{eq:stokes_blend}).

\paragraph{Shading.}
Given the composited normal $\mathbf{n}$, view direction $\mathbf{v}$, and incident radiance $L_i$ from direction $\boldsymbol{\omega}_i$, the per-pixel outgoing radiance is
\begin{equation}
  \begin{aligned}
    L_o ={}& (1-\mv)\,(1-F)\,\frac{\mathbf{a}}{\pi}\,
    \max(\mathbf{n}\!\cdot\!\boldsymbol{\omega}_i,0)\,L_i \\
         &+ \frac{D(\mathbf{h},r)\,
         G(\boldsymbol{\omega}_i,\mathbf{v},r)\,
         F(F_0,\mathbf{v}\!\cdot\!\mathbf{h})}
         {4\,(\mathbf{n}\!\cdot\!\mathbf{v})}\,L_i ,
  \end{aligned}
  \label{eq:rgb_shading}
\end{equation}
where $F$ is the Schlick approximation with $F_0$ from \cref{eq:f0_blend}, $D$ the GGX distribution with $\alpha=r^2$ clamped to at least $0.05^2$, and $G$ the height-correlated Smith term.
The point light is evaluated with \cref{eq:rgb_shading} at its known position and intensity.
Following PhyGaP~\cite{phygap2026}, we represent the environment map as a trainable $6\times64^2$ cubemap. We map texel values $b$ to radiance using $\mathrm{relu}(b+\tfrac12)$ for $b>0$ and $\mathrm{sigmoid}(b)$ otherwise. Roughness-prefiltered mip levels cover $r\in[0.08,0.5]$. We use split-sum shading. A precomputed BRDF lookup table supplies the specular weight $F_0\,A(r,\mathbf{n}\!\cdot\!\mathbf{v})+B(r,\mathbf{n}\!\cdot\!\mathbf{v})$. The diffuse term uses the irradiance map.
In the point-light setting, we use a learned environment map as an ambient term. We do not trace shadow rays to the point light.

\paragraph{Indirect illumination.}
For environment lighting, we use a mesh to test whether the object blocks a reflection ray. We extract the mesh from rendered depth using TSDF fusion at resolution $512$. Then, we retain the largest connected component and build a bounding volume hierarchy (BVH) to accelerate ray--mesh intersection tests. \Cref{sec:supp_impl} gives the extraction and refresh schedule.
For the specular term, we trace a ray in the mirror reflection direction. If the ray is unoccluded, we sample the environment map. If it is occluded, we sample the nearest radiance probe. We place up to $64$ probes at fixed points within the object's bounding box. Each probe is a cubemap with $64\times64$ pixels per face. We rebuild the probe cubemaps every 300 iterations.
Once the mesh exists the diffuse term is also taken from the probes' irradiance.
Point-light scenes use no probes.

\paragraph{Polarimetric conventions.}
We measure $\psi$ (the incidence-plane angle) and $\phi$ (the normal azimuth) in the plane perpendicular to the view ray, using the Stokes reference axis defined in \cref{sec:supp_sim}.
For the specular term under environment lighting, the half vector is taken equal to the normal. For the point light, the true half vector is used. When both contribute, the two polarization factors are mixed in proportion to their radiance.
The Stokes factors multiply the per-channel diffuse and specular radiance in \cref{eq:rgb_shading}.

\begin{table*}[t]
  \centering
  \small
  \setlength{\tabcolsep}{3pt}
  \begin{tabular*}{\textwidth}{@{\extracolsep{\fill}}l ccc ccc ccc ccc@{}}
    \toprule
    & \multicolumn{6}{c}{SMVP3D~\cite{nersp2024}} & \multicolumn{6}{c}{RMVP3D~\cite{nersp2024}} \\
    \cmidrule(lr){2-7}\cmidrule(lr){8-13}
    & \multicolumn{3}{c}{Normal} & \multicolumn{3}{c}{Dark} & \multicolumn{3}{c}{Normal} & \multicolumn{3}{c}{Dark} \\
    \cmidrule(lr){2-4}\cmidrule(lr){5-7}\cmidrule(lr){8-10}\cmidrule(lr){11-13}
    Method & PSNR$\uparrow$ & SSIM$\uparrow$ & CosD$\downarrow$ & PSNR$\uparrow$ & SSIM$\uparrow$ & CosD$\downarrow$ & PSNR$\uparrow$ & SSIM$\uparrow$ & CosD$\downarrow$ & PSNR$\uparrow$ & SSIM$\uparrow$ & CosD$\downarrow$ \\
    \midrule
    Ref-Gaussian~\cite{refgaussian2025} & \rankone{25.18} & \rankone{0.953} & 28.8 & \ranktwo{21.21} & \ranktwo{0.903} & \rankone{35.0} & \rankthree{27.78} & \ranktwo{0.989} & 87.9 & \rankone{26.16} & \rankone{0.984} & 86.1 \\
    IRGS~\cite{irgs} & 23.63 & \rankthree{0.942} & \rankthree{26.9} & \rankone{21.31} & \rankone{0.918} & \ranktwo{36.5} & 25.12 & 0.983 & \rankthree{68.8} & 24.04 & \ranktwo{0.979} & \rankone{57.5} \\
    GIR~\cite{gir} & 22.87 & \rankthree{0.942} & 65.0 & \rankthree{20.56} & \rankthree{0.895} & \rankthree{60.4} & 21.35 & 0.974 & 180.5 & 21.81 & \rankthree{0.972} & 183.0 \\
    PolGS~\cite{polgs} & 22.84 & 0.922 & 41.5 & 18.92 & 0.845 & 61.6 & 24.59 & 0.980 & \ranktwo{60.2} & 22.06 & 0.957 & \ranktwo{59.2} \\
    PhyGaP~\cite{phygap2026} & 24.98 & \ranktwo{0.947} & 27.2 & 19.62 & 0.890 & 64.7 & 25.66 & 0.981 & 123.6 & 24.24 & 0.966 & 64.5 \\
    NeISF++~\cite{neisfpp2025}$^\dagger$ & 12.49 & 0.837 & 369.2 & -- & -- & -- & \rankone{33.42} & \rankone{0.997} & 79.1 & -- & -- & -- \\
    PhyGaP+M & \ranktwo{25.08} & \ranktwo{0.947} & \rankone{26.1} & 19.48 & 0.885 & 63.1 & 26.31 & 0.981 & 121.9 & 20.87 & 0.965 & 67.7 \\
    WiGS ($\mathcal{L}_{\mathrm{wifi}}$) & 24.14 & 0.938 & 46.6 & 19.54 & 0.889 & 71.5 & \ranktwo{28.49} & \rankthree{0.988} & \rankone{52.6} & \ranktwo{25.35} & 0.970 & 62.3 \\
    WiGS (full) & \rankthree{25.07} & \ranktwo{0.947} & \ranktwo{26.3} & 19.67 & 0.888 & 64.5 & 26.41 & 0.982 & 104.5 & \rankthree{24.45} & 0.967 & \rankthree{62.1} \\
    \bottomrule
  \end{tabular*}
  \caption{\textbf{Reconstruction on SMVP3D and RMVP3D.} Expanded SMVP3D and RMVP3D results from \cref{tab:recon}, including SSIM. Results are averaged over david, snail, and squirrel for SMVP3D and BALL, DOG, and FROG for RMVP3D. \ranknote}
  \label{tab:supp_public}
\end{table*}

\begin{table*}[!t]
  \centering
  \small
  \setlength{\tabcolsep}{3pt}
  \begin{tabular*}{\textwidth}{@{\extracolsep{\fill}}l ccc ccc ccc ccc@{}}
    \toprule
    & \multicolumn{6}{c}{Matpreview} & \multicolumn{6}{c}{Teapot} \\
    \cmidrule(lr){2-7}\cmidrule(lr){8-13}
    & \multicolumn{3}{c}{Normal} & \multicolumn{3}{c}{Dark} & \multicolumn{3}{c}{Normal} & \multicolumn{3}{c}{Dark} \\
    \cmidrule(lr){2-4}\cmidrule(lr){5-7}\cmidrule(lr){8-10}\cmidrule(lr){11-13}
    Method & PSNR$\uparrow$ & SSIM$\uparrow$ & CosD$\downarrow$ & PSNR$\uparrow$ & SSIM$\uparrow$ & CosD$\downarrow$ & PSNR$\uparrow$ & SSIM$\uparrow$ & CosD$\downarrow$ & PSNR$\uparrow$ & SSIM$\uparrow$ & CosD$\downarrow$ \\
    \midrule
    \multicolumn{13}{l}{\textit{Metal}} \\
    Ref-Gaussian~\cite{refgaussian2025} & \rankone{29.85} & \rankone{0.990} & 152.8 & \rankone{26.70} & \rankone{0.971} & \ranktwo{169.3} & \rankone{29.58} & \rankone{0.994} & 95.6 & \rankone{25.81} & \ranktwo{0.980} & 110.7 \\
    IRGS~\cite{irgs} & 20.79 & 0.973 & \ranktwo{112.7} & 19.94 & \rankthree{0.963} & \rankone{123.5} & 20.80 & 0.986 & 23.8 & 21.08 & \rankone{0.981} & \ranktwo{25.5} \\
    GIR~\cite{gir} & 21.47 & 0.972 & 227.9 & 21.17 & 0.956 & 225.7 & 20.03 & 0.979 & 127.4 & 19.53 & 0.967 & 127.7 \\
    PolGS~\cite{polgs} & 23.62 & 0.973 & 180.0 & 20.09 & 0.938 & \rankthree{185.8} & 24.69 & 0.985 & \rankone{19.9} & 20.28 & 0.958 & \rankone{22.0} \\
    PhyGaP~\cite{phygap2026} & 22.18 & 0.977 & \rankthree{140.9} & 20.73 & 0.960 & 199.1 & 21.78 & 0.986 & 34.6 & 20.50 & 0.971 & 55.3 \\
    NeISF++~\cite{neisfpp2025}$^\dagger$ & \ranktwo{27.18} & \rankthree{0.981} & \rankone{96.3} & -- & -- & -- & \ranktwo{27.23} & \rankthree{0.991} & \rankthree{22.7} & -- & -- & -- \\
    PhyGaP+M & 26.03 & \ranktwo{0.982} & 145.4 & 21.86 & 0.959 & 192.5 & 26.20 & 0.990 & 24.6 & 21.52 & 0.970 & 39.1 \\
    WiGS ($\mathcal{L}_{\mathrm{wifi}}$) & 26.38 & \ranktwo{0.982} & 193.0 & \ranktwo{24.06} & \ranktwo{0.968} & 188.8 & \rankthree{27.21} & \ranktwo{0.992} & \ranktwo{21.9} & \ranktwo{23.41} & \rankthree{0.979} & 38.1 \\
    WiGS (full) & \rankthree{26.65} & \ranktwo{0.982} & 164.5 & \rankthree{22.60} & 0.958 & 193.8 & 26.76 & \rankthree{0.991} & 24.7 & \rankthree{21.97} & 0.970 & \rankthree{37.9} \\
    \midrule
    \multicolumn{13}{l}{\textit{Ceramic}} \\
    Ref-Gaussian~\cite{refgaussian2025} & \rankone{28.86} & \rankone{0.985} & \ranktwo{89.2} & \rankone{25.88} & \ranktwo{0.975} & \ranktwo{115.5} & 30.16 & \ranktwo{0.992} & 26.2 & \ranktwo{26.71} & \ranktwo{0.986} & \ranktwo{26.2} \\
    IRGS~\cite{irgs} & 27.72 & \rankthree{0.983} & \rankone{49.9} & \ranktwo{24.74} & \rankone{0.978} & \rankone{92.9} & 28.25 & \rankthree{0.991} & \rankone{12.6} & \rankone{27.33} & \rankone{0.990} & \rankone{14.5} \\
    GIR~\cite{gir} & 22.81 & 0.975 & 206.2 & 22.81 & 0.968 & 226.8 & 18.65 & 0.981 & 131.2 & 19.20 & 0.976 & 135.7 \\
    PolGS~\cite{polgs} & 25.06 & 0.977 & 138.0 & 19.06 & 0.945 & 183.4 & 25.94 & 0.985 & 29.6 & 18.97 & 0.962 & \rankthree{34.8} \\
    PhyGaP~\cite{phygap2026} & \ranktwo{28.64} & \rankone{0.985} & 116.6 & 22.71 & \rankthree{0.972} & \rankthree{164.4} & \rankone{31.69} & \rankone{0.993} & \rankthree{14.6} & 24.70 & \rankthree{0.984} & 38.1 \\
    NeISF++~\cite{neisfpp2025}$^\dagger$ & 24.98 & 0.979 & 132.4 & -- & -- & -- & 27.16 & 0.990 & 21.2 & -- & -- & -- \\
    PhyGaP+M & \rankthree{28.40} & \rankone{0.985} & 91.8 & 22.52 & \rankthree{0.972} & 172.4 & \rankthree{31.20} & \ranktwo{0.992} & 19.7 & 24.45 & \rankthree{0.984} & 39.8 \\
    WiGS ($\mathcal{L}_{\mathrm{wifi}}$) & 27.82 & \ranktwo{0.984} & 164.4 & \rankthree{23.80} & \ranktwo{0.975} & 195.0 & \ranktwo{31.51} & \ranktwo{0.992} & 16.3 & \rankthree{26.03} & \ranktwo{0.986} & 46.3 \\
    WiGS (full) & 28.30 & \rankone{0.985} & \rankthree{91.4} & 22.70 & \rankthree{0.972} & 184.2 & 31.18 & \ranktwo{0.992} & \ranktwo{12.7} & 24.46 & \rankthree{0.984} & 41.2 \\
    \bottomrule
  \end{tabular*}
  \caption{\textbf{Reconstruction on Mitsuba gallery objects.} Results for Matpreview and Teapot under both material assignments. \ranknote}
  \label{tab:supp_gallery}
\end{table*}

\section{Wi-Fi Forward Model Details}
\label{sec:supp_wifi}

\paragraph{Mesh facets and link weights.}
To predict object-scattered power on each Tx--Rx link, we use triangles from the mesh described in \cref{sec:supp_render} as scattering elements. We call these elements facets.
We define the object's scope as the visual hull from the training masks, padded by 5\%.
We keep triangles whose centroids lie inside this scope. Each triangle takes the RF score of the nearest surfel within the scope.
If fewer than eight triangles qualify, we use the surfels themselves as scattering elements.
For a link $\ell=(t,j)$ with transmitter position $\mathbf{p}_t$ and receiver position $\mathbf{p}_j$, the geometric weight of facet $k$ with area $A_k$, normal $\mathbf{n}_k$, and center $\mathbf{x}_k$ is
\begin{equation}
  \begin{aligned}
    w_k(\ell) &= \frac{A_k\,|\mathbf{n}_k\!\cdot\!\hat{\mathbf{d}}_t|\,|\mathbf{n}_k\!\cdot\!\hat{\mathbf{d}}_j|}
    {\|\mathbf{x}_k-\mathbf{p}_t\|^2\,\|\mathbf{x}_k-\mathbf{p}_j\|^2} \\
    &\quad {}\times A_t(k)\,A_j(k)\,V_t(k)\,V_j(k)\,H_{tj}(k),
  \end{aligned}
  \label{eq:wifi_weight}
\end{equation}
where $\hat{\mathbf{d}}$ are the unit directions from the facet to the antennas, $A$ is the antenna gain pattern, $V$ is a binary visibility, and $H_{tj}(k)$ is one when the transmitter and the receiver lie on the same side of the facet.
Both antennas are modeled as short dipoles along the scene's up axis $\mathbf{u}$ with gain $1-(\hat{\mathbf{d}}\cdot\mathbf{u})^2$; the constant factor of the dipole pattern is absorbed into $G_{\mathrm{cal}}$.
Visibility is ray-cast against a double-sided BVH of the same mesh, built from the triangles and their reversed copies, with the ray origin offset by $2$\,mm along the ray.
Facet normals carry no consistent orientation, so the cosines enter as absolute values and the same-side test uses the sign of their product.

\paragraph{Fresnel reflectance.}
The power reflectance of a facet at incidence angle $\theta_k$ is
\begin{equation}
  \Gamma(\theta_k,\tilde\varepsilon) = f_s\,|r_s(\theta_k,\tilde\varepsilon)|^2 + (1-f_s)\,|r_p(\theta_k,\tilde\varepsilon)|^2 ,
  \label{eq:wifi_rho}
\end{equation}
with $r_s$, $r_p$ the Fresnel reflection coefficients and $f_s=(\mathbf{e}\cdot\hat{\mathbf{s}})^2$ the fraction of the transmitted polarization in the $s$ plane, where $\mathbf{e}$ is the component of the transmit dipole axis perpendicular to the propagation direction $\mathbf{k}$ and $\hat{\mathbf{s}}=\mathbf{k}\times\mathbf{n}_k$; at normal incidence $f_s=\tfrac12$.
The complex permittivity
\begin{equation}
  \tilde\varepsilon = \varepsilon - j\,\frac{\sigma_c}{\omega\varepsilon_0}
  \label{eq:complex_eps}
\end{equation}
is evaluated at the angular frequency corresponding to $5.18$\,GHz. We substitute the selected pair $(\hat\varepsilon,\hat\sigma_c)$ for $(\varepsilon,\sigma_c)$. The dielectric branch sets $\sigma_c=0$.

\paragraph{Material table.}
The pair $(\hat\varepsilon,\hat\sigma_c)$ is chosen from $\hat\varepsilon\in[2.5,10]$ in steps of $0.25$ and $\hat\sigma_c\in\{10^{4},10^{4.5},\dots,10^{7}\}\,\mathrm{S/m}$. It is a per-scene optimization variable, not the ground-truth material constant of the object.
We hold the current RF scores fixed and evaluate each candidate pair using the confidence-weighted $\ell_1$ loss in \cref{eq:wifi_loss}, then choose the lowest-loss pair for which the weight-averaged conductor reflectance is at least the dielectric reflectance. If no pair qualifies, we use the smallest $\hat\varepsilon$ and the largest $\hat\sigma_c$.
We reselect the material pair whenever we recompute the weights. In addition to the scheduled refreshes in \cref{sec:supp_impl}, these updates occur when the surfel count changes or the mesh first becomes available.

\paragraph{Per-link observation and loss.}
$y_\ell$ is the mean natural-log power over the four trace samples (\cref{sec:supp_sim}) and $v_\ell$ the sample variance divided by the number of samples, so that $c_\ell=1/\sqrt{v_\ell}$ is the inverse standard error of $y_\ell$. Links with a non-finite sample receive the median spread, and the spread is floored at $0.1$ times the median.
The usable links $\mathcal{U}$ are those with finite $y_\ell$, mean power of at least $10^{-3}$ of the strongest link, and non-zero $\sum_k w_k(\ell)$. The confidences are normalized over $\mathcal{U}$.
And the alignment confidence $q_i$ of \cref{eq:align} is zero for surfels outside the scope. If the number of surfels has changed since the last weight refresh, the alignment term and the object-level mean $\mrfbar$ use uniform weights until the next refresh.
The RF scores are optimized with the learning rate of the metalness, $0.01$.

\section{Training and Implementation Details}
\label{sec:supp_impl}
\subsection{Training Schedule and Loss Weights}
All WiGS configurations train for 30k iterations and use the surfel renderer from the first iteration. The first 3k iterations initialize the geometry. At iteration 5k, the volumetric stage ends and we extract the mesh. We refresh it every 1k iterations. \Cref{sec:supp_render,sec:supp_wifi} describe how the mesh is used.
The polarimetric term and its pixel-level mask start at 5k. At $T_{\mathrm{w}}=5\mathrm{k}$, we activate the Wi-Fi term and then refresh its geometric weights every 500 iterations. The alignment term is active on $[5\mathrm{k},15\mathrm{k})$. At $T_m=15\mathrm{k}$, we freeze metalness and initialize the global edge tint, which stays fixed thereafter. We evaluate the object-level gate at every iteration starting at $T_g=6\mathrm{k}$, after a 1,000-iteration Wi-Fi warm-up. The gate disables Stokes supervision when the RF-confidence-weighted mean conductor score satisfies $\bar{\sigma}>\tfrac{1}{2}$ (Eq.~\ref{eq:stokes_gates} in the main paper).
The pixel-level mask reads the metalness map $M(\mathbf{p})$ as rasterized, the alpha-weighted accumulation of $\mv$ without normalization by the accumulated alpha, and the polarimetric loss is averaged over the whole image domain.
Loss weights are $\lambda_{\mathrm{D}}=0.2$, $\lambda_{\mathrm{s}}=10$, $\lambda_{\mathrm{w}}=0.1$, $\lambda_{\mathrm{a}}=1$, and $0.1$, $0.2$, $0.4$, $0.01$ for the normal-consistency, normal-smoothness, mask, and opacity terms, the last from iteration 3k; a small penalty ($0.4$) on the reflection strength of surfels outside the visual hull of the masks is also active, although it does not reach the surfel image.
A run takes about one hour on one GPU.

\subsection{Multi-Instance Scenes}
\label{sec:supp_multi_instance}
For each surfel, we project it into the training views and use a depth-based visibility check to exclude occluded projections. The instance masks in the remaining views vote on its instance label. A surfel without an assigned label inherits the label of its nearest labeled surfel.
For Wi-Fi prediction and RF-to-optical alignment, we pool the RF conductor scores over the surfels assigned to each instance. In single-object scenes, these scores remain independent per surfel.
The object-level gate disables Stokes supervision for the entire scene only when every instance is classified as a conductor. In a scene with one aluminum instance and one ceramic instance, the global gate leaves Stokes supervision active and the pixel-level gate masks pixels classified as conducting. RGB supervision remains active throughout the scene.

\subsection{Renderers of the Compared Methods}
\label{sec:supp_renderers}
\Cref{tab:supp_renderers} lists, from the public code of each method, the scene representation, the light transport, the Fresnel model of the specular term, and whether polarization is rendered.
In the following, $\mathbf{a}$ is the albedo or base color.
\begin{itemize}
  \item \textbf{Ref-Gaussian}~\cite{refgaussian2025}: deferred shading, split-sum cube map, ray-traced reflections on the extracted mesh; Schlick, $F_0=\mathrm{lerp}(0.04,\mathbf{a},s)$ with a per-surfel reflection strength $s$.
  \item \textbf{IRGS}~\cite{irgs}: ray tracing on the surfels for direct and indirect incident light, cube-map environment; Schlick, $F_0=\mathrm{lerp}(0.04,\mathbf{a},m)$ with a per-surfel metallic $m$.
  \item \textbf{GIR}~\cite{gir}: split-sum direct light; SH indirect light and occlusion in a third training stage; Schlick, $F_0=\mathrm{lerp}(0.04,\mathbf{a},m)$ with a per-Gaussian metallic $m$. GIR's third training stage lies beyond the 30k-iteration budget used in the comparison.
  \item \textbf{PolGS}~\cite{polgs}: diffuse color plus a cube-map reflection term; dielectric Fresnel with a fixed index $\eta=1.5$; dielectric Stokes (diffuse and specular).
  \item \textbf{PhyGaP}~\cite{phygap2026}: split-sum $64^2$ cube map; mesh-driven indirect light; dielectric Fresnel, per-surfel $\eta\in[1.3,2.3]$; dielectric Stokes.
  \item \textbf{NeISF++}~\cite{neisfpp2025}: neural SDF, volume rendering; neural incident-light field sampled over the hemisphere, with visibility; polarimetric Fresnel; conductors with a per-point complex index $(\eta,\kappa)$, dielectrics at $\eta=1.5$; the conductor/dielectric mask is an input; conductor-aware Stokes.
  \item \textbf{WiGS (ours)}: split-sum $64^2$ cube map; mesh-driven indirect light; metalness blends dielectric and conductor responses. The RGB conductor uses $F_0^{\mathrm{c}}=\mathbf{a}$. The edge tint $\mathbf{g}$ enters only the conductor Fresnel coefficients for Stokes rendering.
\end{itemize}

\section{Additional Results}
\label{sec:supp_results}

\subsection{Additional Reconstruction Results}
\begin{figure*}[p]
  \centering
  \includegraphics[width=\textwidth,height=0.86\textheight,keepaspectratio]{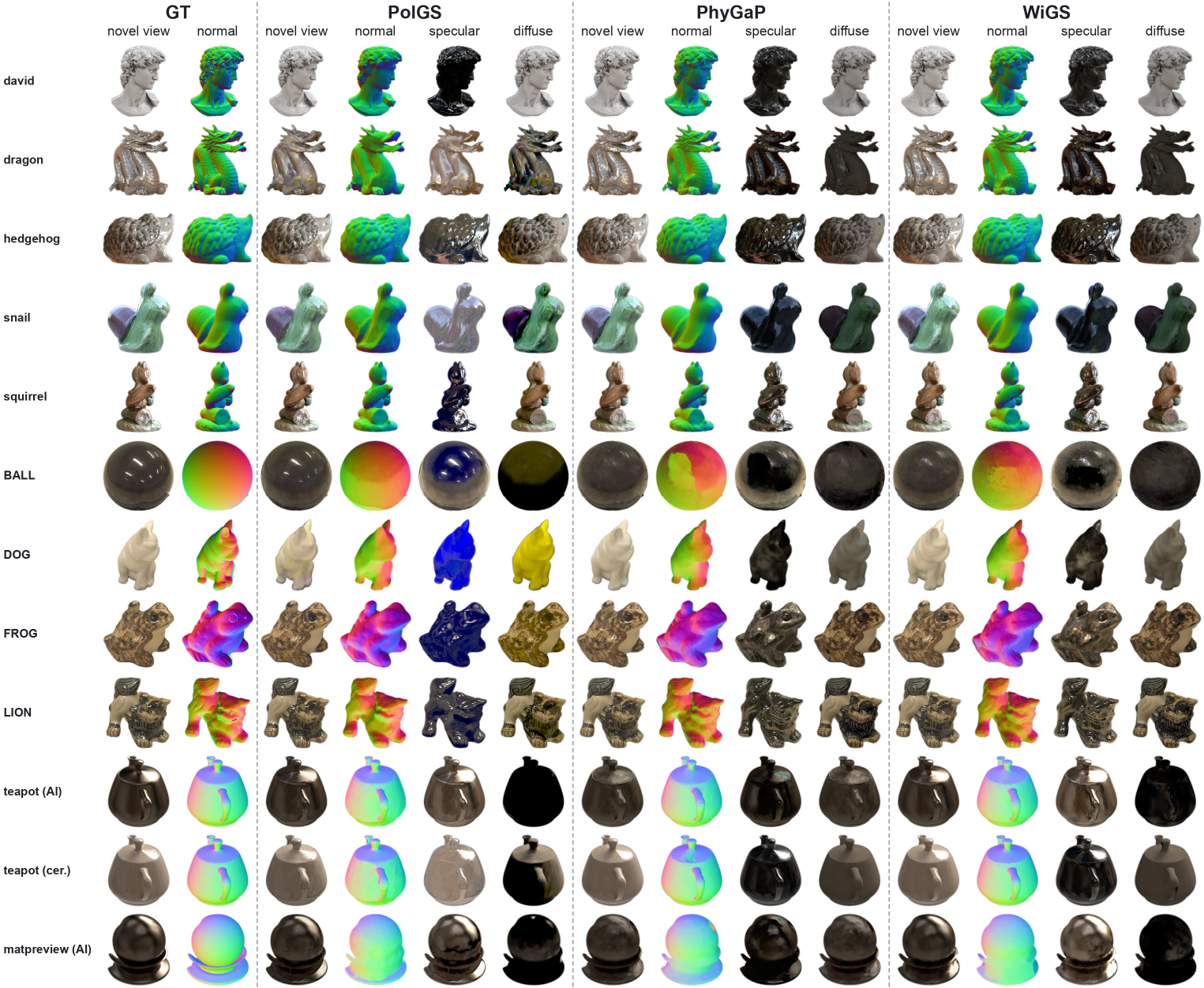}
  \caption{\textbf{Reconstruction on SMVP3D, RMVP3D, and the Mitsuba gallery objects}: held-out view and normals of PolGS, PhyGaP, and WiGS against the ground truth, with the specular and diffuse components of each method.}
  \label{fig:supp_bench}
\end{figure*}

\begin{figure*}[p]
  \centering
  \includegraphics[width=\textwidth,height=0.86\textheight,keepaspectratio]{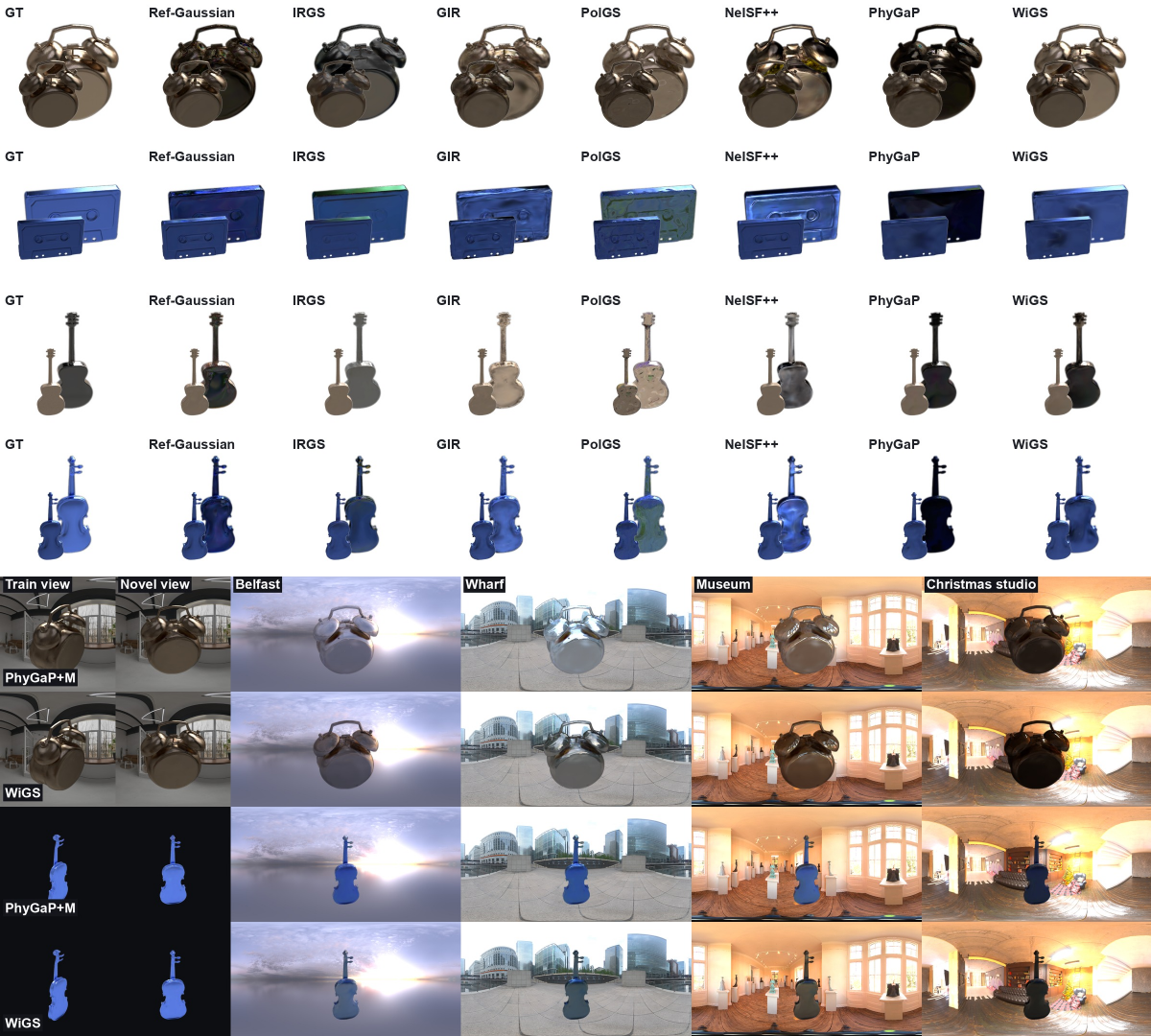}
  \caption{\textbf{Further single-object examples}, in the layout of \cref{fig:qual}: held-out views of four more objects (top) and relighting of two more objects under the four held-out environment maps (bottom).}
  \label{fig:supp_more}
\end{figure*}

\Cref{tab:supp_public} extends the SMVP3D and RMVP3D results in \cref{tab:recon} by adding SSIM and dark-light results. \Cref{tab:supp_gallery} reports PSNR, SSIM, and CosD for the Mitsuba gallery objects Matpreview and Teapot under normal and dark lighting, with both metal and ceramic assignments. \Cref{tab:supp_public_dark} summarizes dark-light PSNR and CosD for SMVP3D and RMVP3D and for the Mitsuba teapot.
\Cref{fig:supp_bench} shows held-out views and surface normals for SMVP3D, RMVP3D, and the Mitsuba gallery objects. \Cref{fig:supp_more} shows additional single-object examples of novel view synthesis and relighting.

\subsection{Additional Mixed-Material Results}
\Cref{tab:supp_twin_dark} reports results under dark lighting. \Cref{tab:supp_mixed_groups} breaks down the studio results in \cref{tab:twin,tab:supp_twin_dark} by scene type (see \cref{sec:supp_inventory}). \Cref{tab:mixed} includes the same-material controls.

\begin{table*}[p]
\centering
\renewcommand{\arraystretch}{0.90}
\setlength{\abovecaptionskip}{3pt}
\begin{minipage}[t]{0.49\textwidth}
\vspace{0pt}
{\centering
  \fontsize{7}{8}\selectfont
  \setlength{\tabcolsep}{1.05pt}
    \begin{tabular}{l cc|cc}
    \toprule
    & \multicolumn{2}{c|}{SMVP3D~\cite{nersp2024} (ceramic)} & \multicolumn{2}{c}{RMVP3D~\cite{nersp2024} (ceramic)} \\
    \cmidrule(lr){2-3}\cmidrule(lr){4-5}
    Method & PSNR$\uparrow$ & CosD$\downarrow$ & PSNR$\uparrow$ & CosD$\downarrow$ \\
    \midrule
    Ref-Gaussian~\cite{refgaussian2025}    & \ranktwo{21.21} & \rankone{35.0} & \rankone{26.16} & 86.1 \\
    IRGS~\cite{irgs}                       & \rankone{21.31} & \ranktwo{36.5} & 24.04 & \rankone{57.5} \\
    GIR~\cite{gir}                         & \rankthree{20.56} & \rankthree{60.4} & 21.81 & 183.0 \\
    PolGS~\cite{polgs}                     & 18.92 & 61.6 & 22.06 & \ranktwo{59.2} \\
    PhyGaP~\cite{phygap2026}               & 19.62 & 64.7 & 24.24 & 64.5 \\
    NeISF++~\cite{neisfpp2025}$^\dagger$   &  &  & -- & -- \\
    \midrule
    PhyGaP+M                               & 19.48 & 63.1 & 20.87 & 67.7 \\
    WiGS ($\mathcal{L}_{\mathrm{wifi}}$)   & 19.54 & 71.5 & \ranktwo{25.35} & 62.3 \\
    WiGS (full)                            & 19.67 & 64.5 & \rankthree{24.45} & \rankthree{62.1} \\
    \midrule
    & \multicolumn{2}{c|}{Mitsuba teapot, metal} & \multicolumn{2}{c}{Mitsuba teapot, ceramic} \\
    \cmidrule(lr){2-3}\cmidrule(lr){4-5}
    Method & PSNR$\uparrow$ & CosD$\downarrow$ & PSNR$\uparrow$ & CosD$\downarrow$ \\
    \midrule
    Ref-Gaussian~\cite{refgaussian2025}    & \rankone{25.81} & 110.7 & \ranktwo{26.71} & \ranktwo{26.2} \\
    IRGS~\cite{irgs}                       & 21.08 & \ranktwo{25.5} & \rankone{27.33} & \rankone{14.5} \\
    GIR~\cite{gir}                         & 19.53 & 127.7 & 19.20 & 135.7 \\
    PolGS~\cite{polgs}                     & 20.28 & \rankone{22.0} & 18.97 & \rankthree{34.8} \\
    PhyGaP~\cite{phygap2026}               & 20.50 & 55.3 & 24.70 & 38.1 \\
    NeISF++~\cite{neisfpp2025}$^\dagger$   &  &  &  &  \\
    \midrule
    PhyGaP+M                               & 21.52 & 39.1 & 24.45 & 39.8 \\
    WiGS ($\mathcal{L}_{\mathrm{wifi}}$)   & \ranktwo{23.41} & 38.1 & \rankthree{26.03} & 46.3 \\
    WiGS (full)                            & \rankthree{21.97} & \rankthree{37.9} & 24.46 & 41.2 \\
    \bottomrule
  \end{tabular}
  \caption{\textbf{SMVP3D, RMVP3D, and the Mitsuba teapot at the dark light level.} \ranknote}
  \label{tab:supp_public_dark}
\par}
\vspace{9pt}
{\centering
  \fontsize{7}{8}\selectfont
  \setlength{\tabcolsep}{1.05pt}
    \begin{tabular}{l ccc|ccc}
    \toprule
    & \multicolumn{3}{c|}{Studio environment map} & \multicolumn{3}{c}{Room point light} \\
    \cmidrule(lr){2-4}\cmidrule(lr){5-7}
    Method & PSNR$\uparrow$ & Acc.$\uparrow$ & Disc.$\uparrow$ & PSNR$\uparrow$ & Acc.$\uparrow$ & Disc.$\uparrow$ \\
    \midrule
    Ref-Gaussian~\cite{refgaussian2025}    & \rankone{23.24}/\rankone{26.19} & -- & -- & \rankone{24.95}/\rankone{27.16} & -- & -- \\
    IRGS~\cite{irgs}                       & 19.54/25.33 & -- & -- & \rankthree{22.72}/26.30 & -- & -- \\
    GIR~\cite{gir}                         & 15.71/16.90 & \ranktwo{0.92}/\rankthree{0.33} & \rankthree{0.12} & 17.53/17.42 & \ranktwo{0.50}/\rankthree{0.67} & \rankthree{0.03} \\
    PolGS~\cite{polgs}                     & 17.69/18.74 & -- & -- & 20.33/20.46 & -- & -- \\
    PhyGaP~\cite{phygap2026}               & 19.20/\rankthree{25.46} & -- & -- & 21.71/26.37 & -- & -- \\
    \midrule
    PhyGaP+M                               & \rankthree{19.98}/\ranktwo{25.53} & \rankthree{0.50}/\rankone{1.00} & \ranktwo{0.25} & 22.48/\ranktwo{26.75} & \rankthree{0.08}/\ranktwo{0.83} & \ranktwo{0.04} \\
    WiGS (full)                            & \ranktwo{20.09}/25.14 & \rankone{1.00}/\ranktwo{0.92} & \rankone{0.66} & \ranktwo{23.02}/\rankthree{26.46} & \rankone{1.00}/\rankone{0.92} & \rankone{0.63} \\
    \bottomrule
  \end{tabular}
  \caption{\textbf{Mixed-material scenes at the dark light level}, with the layout of \cref{tab:twin}.}
  \label{tab:supp_twin_dark}
\par}
\vspace{9pt}
{\centering
  \fontsize{7}{8}\selectfont
  \setlength{\tabcolsep}{1.05pt}
    \begin{tabular}{l ccc|ccc}
    \toprule
    & \multicolumn{3}{c|}{Two copies (6 scenes)} & \multicolumn{3}{c}{Two geometries (6 scenes)} \\
    \cmidrule(lr){2-4}\cmidrule(lr){5-7}
    Method & PSNR$\uparrow$ & Acc.$\uparrow$ & Disc.$\uparrow$ & PSNR$\uparrow$ & Acc.$\uparrow$ & Disc.$\uparrow$ \\
    \midrule
    \multicolumn{7}{l}{\textit{Normal light level}} \\
    Ref-Gaussian~\cite{refgaussian2025}    & \rankone{27.69}/\rankone{30.09} & -- & -- & \rankone{26.62}/\rankthree{30.61} & -- & -- \\
    IRGS~\cite{irgs}                       & \rankthree{22.95}/27.79 & -- & -- & 18.59/24.98 & -- & -- \\
    GIR~\cite{gir}                         & 16.00/15.62 & \rankone{1.00}/\ranktwo{0.67} & \ranktwo{0.17} & 16.41/18.09 & \ranktwo{0.83}/\rankthree{0.33} & \rankthree{0.07} \\
    PolGS~\cite{polgs}                     & 19.17/22.98 & -- & -- & 21.28/25.61 & -- & -- \\
    PhyGaP~\cite{phygap2026}               & 22.38/\rankthree{29.48} & -- & -- & 21.34/\rankone{31.43} & -- & -- \\
    \midrule
    PhyGaP+M                               & 22.56/29.47 & \ranktwo{0.17}/\rankone{1.00} & \rankthree{0.16} & \rankthree{23.97}/30.49 & \rankthree{0.67}/\rankone{1.00} & \ranktwo{0.39} \\
    WiGS (full)                            & \ranktwo{24.39}/\ranktwo{30.04} & \rankone{1.00}/\rankone{1.00} & \rankone{0.65} & \ranktwo{25.10}/\ranktwo{31.09} & \rankone{1.00}/\ranktwo{0.83} & \rankone{0.72} \\
    \midrule
    \multicolumn{7}{l}{\textit{Dark light level}} \\
    Ref-Gaussian~\cite{refgaussian2025}    & \rankone{22.92}/\ranktwo{25.44} & -- & -- & \rankone{23.56}/\rankone{26.94} & -- & -- \\
    IRGS~\cite{irgs}                       & \ranktwo{20.97}/\rankone{26.20} & -- & -- & 18.11/24.45 & -- & -- \\
    GIR~\cite{gir}                         & 15.92/16.27 & \rankone{1.00}/\ranktwo{0.33} & \ranktwo{0.15} & 15.49/17.53 & \ranktwo{0.83}/\rankthree{0.33} & \rankthree{0.09} \\
    PolGS~\cite{polgs}                     & 17.61/18.06 & -- & -- & 17.76/19.41 & -- & -- \\
    PhyGaP~\cite{phygap2026}               & 19.31/24.25 & -- & -- & 19.09/\ranktwo{26.66} & -- & -- \\
    \midrule
    PhyGaP+M                               & 19.43/\rankthree{24.46} & \ranktwo{0.33}/\rankone{1.00} & \rankthree{0.12} & \ranktwo{20.53}/\rankthree{26.61} & \rankthree{0.67}/\rankone{1.00} & \ranktwo{0.38} \\
    WiGS (full)                            & \rankthree{19.75}/24.41 & \rankone{1.00}/\rankone{1.00} & \rankone{0.64} & \rankthree{20.44}/25.86 & \rankone{1.00}/\ranktwo{0.83} & \rankone{0.67} \\
    \bottomrule
  \end{tabular}
  \caption{\textbf{Mixed-material scenes by scene type.} Studio environment lighting. Paired values are aluminum / ceramic.}
  \label{tab:supp_mixed_groups}
\par}
\end{minipage}\hfill
\begin{minipage}[t]{0.49\textwidth}
\vspace{0pt}
{\centering
  \fontsize{7}{8}\selectfont
  \setlength{\tabcolsep}{1.05pt}
    \begin{tabular}{lcccc}
    \toprule
    & \multicolumn{2}{c}{Mixed PSNR$\uparrow$} & \multicolumn{2}{c}{Control PSNR$\uparrow$} \\
    \cmidrule(lr){2-3}\cmidrule(lr){4-5}
    Method & Al instance & Ceramic instance & Al\,+\,Al & Ceramic\,+\,ceramic \\
    \midrule
    Ref-Gaussian~\cite{refgaussian2025}    & \rankone{27.11}/\rankone{24.04} & 28.92/\rankone{26.21} & \rankone{26.60}/\rankone{24.16} & 27.93/\rankone{25.68}\\
    IRGS~\cite{irgs}                       & 23.61/\ranktwo{22.40} & 25.70/24.79 & 22.89/\ranktwo{21.79} & 24.69/24.18\\
    GIR~\cite{gir}                         & 15.98/16.14 & 14.47/15.27 & 16.63/16.62 & 14.10/14.76\\
    PolGS~\cite{polgs}                     & 20.71/18.83 & 21.70/18.94 & 21.04/18.72 & 22.32/20.66\\
    PhyGaP~\cite{phygap2026}               & 24.33/20.14 & \rankthree{29.09}/24.82 & 24.32/19.87 & \rankthree{28.93}/\rankthree{24.49}\\
    PhyGaP+M                               & \rankthree{24.73}/20.77 & \ranktwo{29.24}/\ranktwo{25.08} & \rankthree{25.22}/\rankthree{20.98} & \ranktwo{28.95}/\ranktwo{24.66}\\
    WiGS (full)                            & \ranktwo{25.24}/\rankthree{20.79} & \rankone{29.27}/\rankthree{24.88} & \ranktwo{25.92}/20.87 & \rankone{29.00}/24.39\\
    \bottomrule
  \end{tabular}\par
  \vspace{5pt}
    \begin{tabular}{lccc}
    \toprule
    & \multicolumn{3}{c}{Metalness $\hat{m}$ in the mixed scene} \\
    \cmidrule(lr){2-4}
    Method & Al instance$\uparrow$ & Ceramic instance$\downarrow$ & Disc.$\uparrow$ \\
    \midrule
    Ref-Gaussian~\cite{refgaussian2025}    & -- & -- & -- \\
    IRGS~\cite{irgs}                       & -- & -- & -- \\
    GIR~\cite{gir}                         & \rankthree{0.44}/\rankthree{0.41} & \ranktwo{0.45}/\rankthree{0.41} & \rankthree{-0.01}/\rankthree{-0.00} \\
    PolGS~\cite{polgs}                     & -- & -- & -- \\
    PhyGaP~\cite{phygap2026}               & -- & -- & -- \\
    PhyGaP+M                               & \ranktwo{0.60}/\ranktwo{0.42} & \rankthree{0.47}/\ranktwo{0.28} & \ranktwo{0.13}/\ranktwo{0.14} \\
    WiGS (full)                            & \rankone{0.77}/\rankone{0.75} & \rankone{0.09}/\rankone{0.08} & \rankone{0.69}/\rankone{0.67} \\
    \bottomrule
  \end{tabular}
  \caption{\textbf{Two-instance scenes and same-material controls.} Extends \cref{tab:twin}. Control PSNR covers the whole scene. Paired values are normal / dark.}
  \label{tab:mixed}
\par}
\vspace{9pt}
{\centering
  \fontsize{7}{8}\selectfont
  \begin{tabular}{lcc}
    \toprule
    Method & Studio envmap & Room point light \\
    \midrule
    GIR & 0.16/0.19 & 0.02/0.02 \\
    PhyGaP+M & \rankthree{0.60}/\rankthree{0.48} & \rankthree{0.39}/\rankthree{0.20} \\
    WiGS ($\mathcal{L}_{\mathrm{wifi}}$) & \ranktwo{0.73}/\ranktwo{0.65} & \ranktwo{0.63}/\ranktwo{0.63} \\
    WiGS (full) & \rankone{0.82}/\rankone{0.76} & \rankone{0.76}/\rankone{0.67} \\
    \bottomrule
  \end{tabular}
  \caption{\textbf{Single-object material discriminability} ($\uparrow$). Each cell reports normal / dark light.}
  \label{tab:supp_single_disc}
\par}
\vspace{9pt}
{\centering
  \fontsize{7}{8}\selectfont
  \begin{tabular}{lcc}
    \toprule
    Method & Aluminum error & Ceramic error \\
    \midrule
    GIR & \ranktwo{0.42}/\ranktwo{0.44} & \rankthree{0.50}/\rankthree{0.48} \\
    PhyGaP+M & \rankthree{0.47}/\rankthree{0.61} & \ranktwo{0.27}/\ranktwo{0.24} \\
    WiGS (full) & \rankone{0.20}/\rankone{0.20} & \rankone{0.14}/\rankone{0.15} \\
    \bottomrule
  \end{tabular}
  \caption{\textbf{Instance-level metalness error in mixed-material scenes} ($\downarrow$). Each cell reports normal / dark light.}
  \label{tab:supp_mixed_metalness_error}
\par}
\vspace{9pt}
{\centering
  \fontsize{7}{8}\selectfont
  \setlength{\tabcolsep}{1.05pt}
  \begin{tabular}{l cc cc}
    \toprule
    & \multicolumn{2}{c}{Fit error} & \multicolumn{2}{c}{Material acc.$\uparrow$} \\
    \cmidrule(lr){2-3}\cmidrule(lr){4-5}
    Renderer configuration & RGB$\downarrow$ & Stokes$\downarrow$ & Metal (\%) & Ceramic (\%) \\
    \midrule
    Dielectric-only (PhyGaP renderer)        & 16.3 &  \rankthree{5.1} & -- & -- \\
    Metallic RGB + dielectric Stokes         & \rankthree{10.9} & 14.0 & \ranktwo{53} & \rankone{100} \\
    Unified RGB + conductor-aware Stokes     &  \ranktwo{8.5} &  \ranktwo{3.6} & \rankone{100} & \rankone{100} \\
    Full (two-stage, edge tint)              &  \rankone{8.4} &  \rankone{2.7} & \rankone{100} & \rankone{100} \\
    \bottomrule
  \end{tabular}

  \caption{\textbf{Controlled renderer evaluation.} Held-out RGB and Stokes errors and material classification accuracy.}
  \label{tab:renderer}
\par}
\end{minipage}
\end{table*}

\subsection{Metalness Discrimination and Instance Error}
\label{sec:supp_metalness_metrics}
\paragraph{Single-object material twins.}
For each pair with matched geometry, color, and lighting, we define discriminability as the mean per-surfel metalness of the aluminum twin minus that of the ceramic twin. We average the differences across matched pairs within each lighting condition (\cref{tab:supp_single_disc}).

\begin{figure*}[p]
  \centering
  \includegraphics[width=\textwidth,height=0.86\textheight,keepaspectratio]{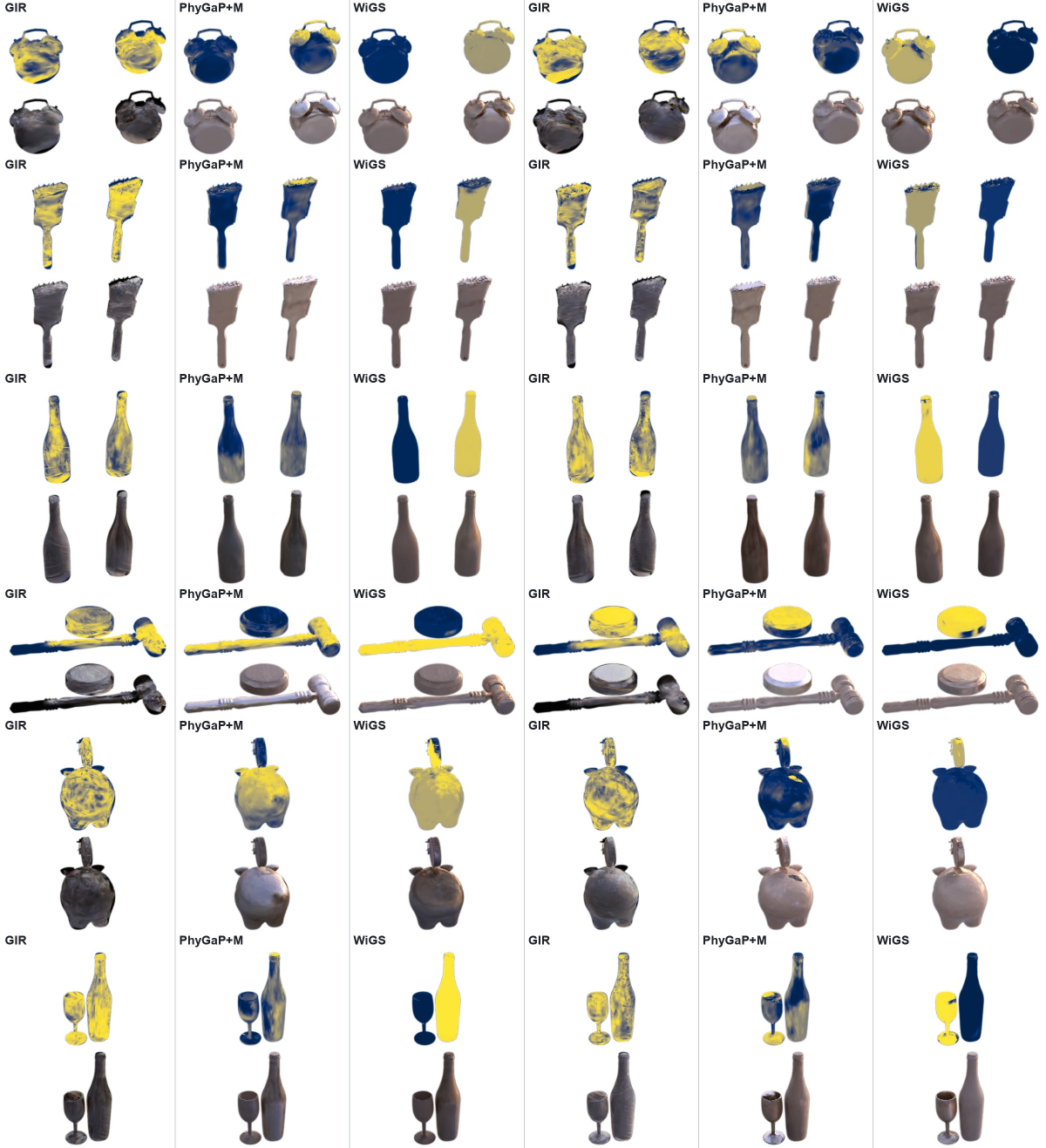}
  \caption{\textbf{All mixed-material scenes}, in the layout of \cref{fig:qual}(c): estimated metalness (upper row of each scene) and the relit held-out view (lower row), for both aluminum/ceramic assignments of each of the six layouts.}
  \label{fig:supp_more_mixed}
\end{figure*}

\paragraph{Mixed-material scenes.}
We use the mean rendered metalness $\bar m$ inside each instance mask, as in the mixed-scene discriminability evaluation. The instance-level absolute errors are $|1-\bar m|$ for aluminum and $|\bar m|$ for ceramic. We average these errors separately for each material within each light level (\cref{tab:supp_mixed_metalness_error}). \Cref{fig:supp_more_mixed} shows the estimated metalness for all six layouts.

\subsection{Controlled Renderer Evaluation}
\label{sec:exp_renderer}
We evaluate 17 scenes: 14 single-object scenes and three two-object scenes with different geometries. The material configurations are white aluminum, blue aluminum, and white ceramic. Each renderer fits per-object material parameters to the training RGB and Stokes views. We report held-out mean absolute errors ($\times 10^{-2}$) in linear RGB and in $S_1$ and $S_2$ normalized by the mean object $S_0$. Material accuracy uses $\mv>0.5$ for aluminum. The dielectric-only renderer has no metalness parameter.

\begin{figure*}[p]
  \centering
  \includegraphics[width=\textwidth,height=0.86\textheight,keepaspectratio]{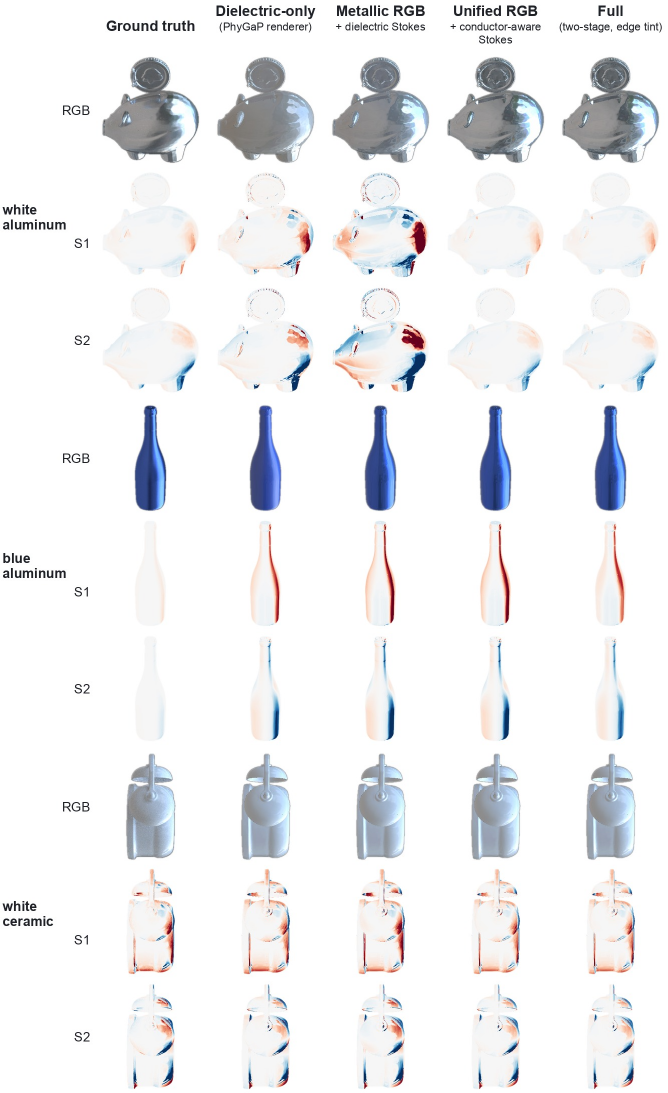}
  \caption{Controlled renderer comparisons (\cref{sec:exp_renderer}): fitted RGB and Stokes images of the four renderer configurations against the ground truth on representative conductors and dielectrics.}
  \label{fig:supp_renderer}
\end{figure*}

With geometry and illumination fixed to ground truth, adding conductor-aware Stokes to metallic RGB reduces the held-out Stokes error from 14.0 to 3.6 and raises aluminum classification accuracy from 53\% to 100\%, with ceramic accuracy at 100\% in both configurations (\cref{tab:renderer}). The full two-stage configuration further reduces the Stokes error to 2.7 while retaining 100\% accuracy for both materials under this controlled setup. \Cref{fig:supp_renderer} compares the fitted RGB and Stokes images with ground truth.
\clearpage
\clearpage

\end{document}